\pdfoutput=1
\documentclass[10pt,twocolumn,letterpaper]{article}

\usepackage[pagenumbers]{cvpr}

\newcommand{\projecturl}{https://relay-3r.github.io/Relay3R.io/}

\newlength{\relaySuppTextfloatsep}
\newlength{\relaySuppFloatsep}
\newlength{\relaySuppCaptionSkip}
\usepackage[T1]{fontenc}
\usepackage{placeins}
\ifdefined\relaySupplementaryFormat
\else
\fi
\usepackage{colortbl}
\definecolor{relayblue}{RGB}{210,234,246}
\newsavebox{\relaytablebox}
\NewDocumentEnvironment{relaytabular}{m m m +b}{%
    \begingroup
    \setlength{\tabcolsep}{0pt}%
    \sbox{\relaytablebox}{\begin{tabular}{#3}#4\end{tabular}}%
    \setlength{\tabcolsep}{\dimexpr(#1-\wd\relaytablebox)/\numexpr2*#2\relax\relax}%
    \begin{tabular}{#3}#4\end{tabular}%
    \endgroup
}{}

\usepackage{microtype}

\usepackage[normalem]{ulem}
\newif\ifshowchanges
\showchangestrue
\ifshowchanges
  \DeclareRobustCommand{\deleted}[1]{{\color{black}\sout{#1}}}
  
\else
  \DeclareRobustCommand{\deleted}[1]{}
  
\fi

\showchangesfalse

\providecommand{\DeclareUnicodeCharacter}[2]{}
\DeclareUnicodeCharacter{00D7}{\ensuremath{\times}}
\DeclareUnicodeCharacter{2013}{--}
\DeclareUnicodeCharacter{2014}{---}

\usepackage{algorithm}
\usepackage{algpseudocode}

\algrenewcommand\algorithmiccomment[1]{\hfill\textcolor{black!60}{\scriptsize$\triangleright$\,#1}}

\definecolor{cvprblue}{rgb}{0.21,0.49,0.74}
\usepackage[breaklinks,colorlinks,allcolors=cvprblue]{hyperref}

\title{Relay3R: Rethinking Frame Participation in Feed-Forward 3D Reconstruction}

\author{
Lanbo Xu$^{1}$ \quad
Liang Guo$^{1}$ \quad
Caigui Jiang$^{1*}$ \quad
Cheng Wang$^{2*}$ \\[2pt]
{\small $^{1}$State Key Laboratory of Human-Machine Hybrid Augmented Intelligence,}\\[-1pt]
{\small Institute of Artificial Intelligence and Robotics, Xi'an Jiaotong University, China}\\[1pt]
{\small $^{2}$University of East Anglia, Norwich, NR47TJ, United Kingdom}\\[1pt]
{\footnotesize $^{*}$Corresponding author}
}

\begin{document}

% Main-paper layout only: identical to main.tex.
\makeatletter
\renewcommand{\paragraph}{\@startsection{paragraph}{4}{\z@}%
  {4pt plus 1pt minus 1pt}{-1em}{\normalfont\normalsize\bfseries}}
\makeatother

% Add the non-floating teaser to the full-width title block, identical to main.tex.
\makeatletter
\apptocmd{\@maketitle}{\vspace{-22pt}
\noindent
\begin{minipage}{\textwidth}
    \centering
    \captionsetup{hypcap=false,skip=3pt}
    \includegraphics[
        width=\linewidth,
        keepaspectratio,
        pagebox=mediabox
    ]{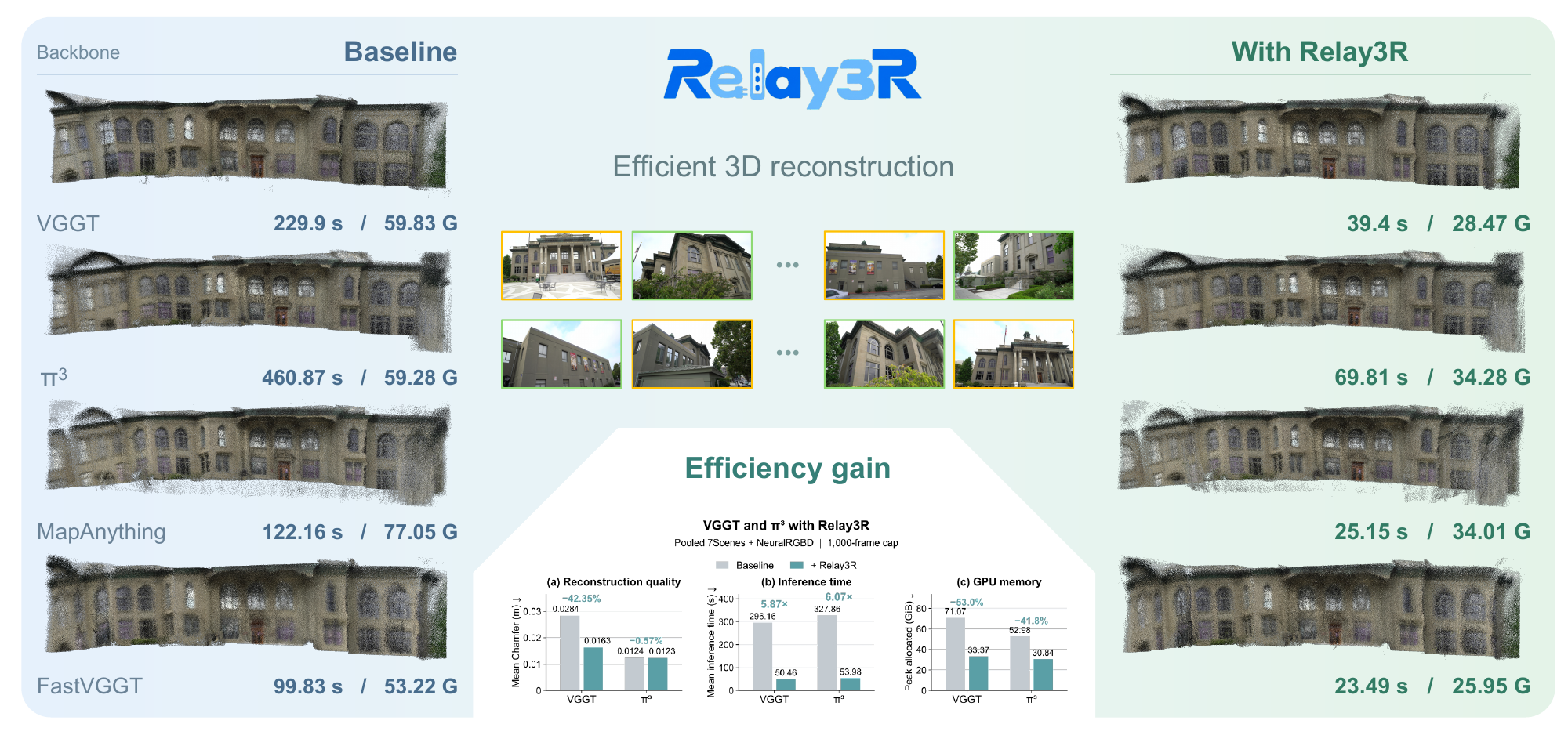}
    \captionof{figure}{\textbf{Relay3R across reconstruction systems.}
    Point clouds of Courthouse (1,106 frames) from Tanks and
    Temples~\cite{knapitsch2017tanks}, reconstructed by four models without
    (left) and with (right) Relay3R; input views are shown in the centre.
    FastVGGT, an accelerated variant of VGGT, is included to demonstrate
    complementary acceleration.
    Labels give the inference time and peak GPU memory (GiB).
    Inset: Chamfer error, time and memory of VGGT and $\pi^3$, averaged over
    7Scenes and NeuralRGBD with sequences of up to 1,000 frames.}
    \label{fig:teaser}
\end{minipage}
\par
\vspace{6pt}
}{}{%
    \PackageError{relay3r}{Could not insert the teaser into the title block}%
    {Check the definition of \string\@maketitle\space in the conference style.}%
}
\makeatother

\maketitle

% End the abstract paragraph before adding discardable post-paragraph space.
\renewcommand{\endabstract}{\par\vspace{12pt}}
\begin{abstract}
Feed-forward 3D reconstruction models pass every video
frame through an expensive backbone. Is this necessary? On NeuralRGBD, passing 101 of 200 frames through the backbone
and recovering the rest geometrically is $3.00\times$ faster and uses 33.1\%
less GPU memory, with a slight increase in Chamfer error. On
7Scenes, with points constructed identically, 69 backbone frames plus
geometric recovery give a 4.25\% lower mean Chamfer error than all 200
frames. We
therefore propose \textbf{Relay3R}, a training-free accelerator that
separates the frames a frozen backbone processes from the frames that
contribute observations. The backbone reconstructs
a few motion-balanced anchor frames; every other frame is matched to its two
neighbouring anchors by optical flow, giving its camera by dual-anchor PnP
and its dense geometry by reliability-aware fusion. Relay3R
needs only the camera and geometry outputs of VGGT, $\pi^3$ and MapAnything, and
supports LoGeR through an adapter. At 200 frames, Relay3R makes four backbones 2.96--5.0$\times$ faster with 31--46\% less peak GPU memory, at the cost of a higher rotation error on some backbones. The gains grow with sequence length, reaching 5.9$\times$ and 53\% for VGGT at 1,000 frames. It also combines with token-level accelerators, making them a further 2.75--3.26$\times$ faster.
\par\vspace{4pt}\noindent
\textup{\textbf{Project page:}
{\footnotesize\href{\projecturl}{\texttt{\projecturl}}}}
\end{abstract}

\section{Introduction}
\label{sec:intro}

\begin{figure*}[!t]
    \centering
    \includegraphics[width=\textwidth]{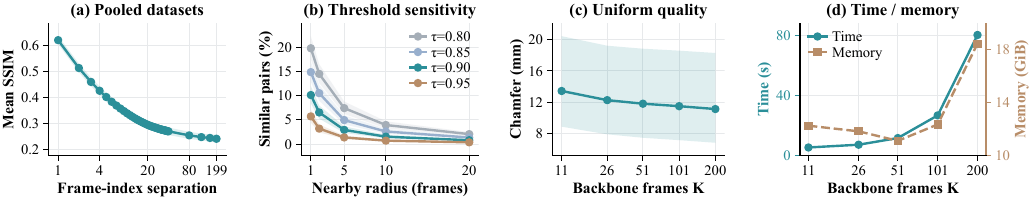}
    \caption{\textbf{Visual repetition and backbone participation.}
    (a,b) Frame similarity (SSIM on $160\times120$ grayscale frames) pooled
    over NeuralRGBD~\cite{azinovic2022neuralrgbd}, 7Scenes~\cite{shotton2013scene}, TUM~\cite{sturm2012tum} and ScanNet~\cite{dai2017scannet}, with at most 200 frames and
    equal weight per sequence; adjacent frames have a mean SSIM of 0.622.
    (c,d) Chamfer error, time and peak memory on NeuralRGBD when $K$ of 200
    uniformly spaced frames pass through the backbone and all 200 are
    reconstructed ($518\times392$, RTX 3090).
    Bands are 95\% bootstrap intervals over sequences.
    At $K=200$, points are also built by depth--camera unprojection,
    not by VGGT's point-map head.}
    \label{fig:backbone_participation_budget}
    \label{fig:frame_participation_diagnostics}
\end{figure*}

\begin{figure}[!t]
    \centering
    \includegraphics[width=\linewidth]{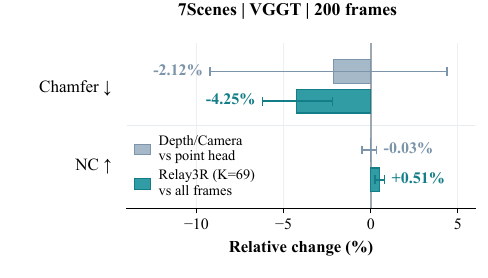}
    \caption{\textbf{Point construction and frame participation on 7Scenes.}
    VGGT, 200 frames, $518\times392$.
    Gray-blue: full-frame depth--camera unprojection relative to the
    point-map head.
    Teal: Relay3R with $K=69$ relative to $K=200$, both with depth--camera
    unprojection. Bars show the relative change of the mean metric and
    whiskers the 95\% paired bootstrap intervals.
    Lower is better for Chamfer, higher for NC.}
    \label{fig:output_representation}
\end{figure}

Feed-forward models such as VGGT~\cite{wang2025vggt} and
$\pi^3$~\cite{wang2026pi3} predict cameras and dense geometry for a set of
images in a single forward pass. Their cost, however, grows quickly with
the number of frames, as global attention is quadratic in the number of
image tokens~\cite{vaswani2017attention}: on a 24\,GB GPU, VGGT runs out of
memory at 500 frames (Tab.~\ref{tab:7scenes_vggt_reconstruction}).

Existing accelerators make each frame cheaper by merging tokens or
sparsifying attention inside the
network~\cite{shen2026fastvggt,wang2026flashvggt,chen2026come,wang2026blocksparse,ren2026speed3r,deng2026saf3r}.
Every frame still passes through the backbone. We ask a different question:
must every frame pass through the backbone at all?

Dropping frames loses their information and outputs. We distinguish
\emph{participation}, when the backbone processes a frame, from
\emph{observation}, when its pixels constrain reconstruction. Current models
tie these roles together; instead, only some frames need to participate,
while all frames remain observed through inexpensive image correspondences.

Two empirical observations support this. First, videos are repetitive, to a
dataset-dependent degree. On NeuralRGBD~\cite{azinovic2022neuralrgbd},
70.6\% of adjacent frame pairs have SSIM~\cite{wang2004ssim} $\geq0.90$,
against 10.13\% when four datasets are pooled
(Fig.~\ref{fig:frame_participation_diagnostics}a,b). Visual similarity does
not guarantee redundant geometry, so we test this directly: passing 101 of
200 uniformly spaced NeuralRGBD frames through the backbone and recovering
the others geometrically gives a $3.00\times$ speedup and 33.1\% lower peak
GPU memory, with a slight increase in Chamfer error
(Fig.~\ref{fig:frame_participation_diagnostics}c,d).

Second, recovered frames need not be less accurate than predicted ones.
Points unprojected from the predicted depth and cameras lie on the image
rays by construction, and can be more accurate than the output of a
point-map head~\cite{wang2025vggt}. On 7Scenes~\cite{shotton2013scene}
(Fig.~\ref{fig:output_representation}), with unprojection used in both
settings, 69 backbone frames plus geometric recovery of the other 131 give
a 4.25\% lower Chamfer error than passing all 200 frames through the backbone.
Fewer backbone frames do not mean fewer observations: the remaining images
still guide reconstruction by matching their content to processed frames
(Sec.~\ref{sec:experiments_ablation}).

We propose \textbf{Relay3R}, a training-free accelerator outside a frozen
backbone that separates \emph{backbone participation} from \emph{observation
use}. It reconstructs anchors selected primarily for temporal coverage and
matches every other frame to its bracketing anchors by optical flow.
Joint dual-anchor PnP recovers cameras, while reliability-aware fusion of
flow-propagated and rigidly transported anchor geometry recovers dense
geometry (Fig.~\ref{fig:pipeline}).

Relay3R uses only the cameras and geometry that a model outputs, so it
applies to VGGT, $\pi^3$ and MapAnything~\cite{keetha2026mapanything} as black
boxes; LoGeR~\cite{zhang2026loger}, which processes sequences in windows,
needs a model-specific adapter. It can also be combined with token-level
accelerators. On ScanNet~\cite{dai2017scannet} sequences of at most 200 frames, it speeds up the
four backbones by
$2.96$--$5.00\times$ and lowers peak memory by 30.9--46.4\%; ATE changes
little, but the relative rotation error rises by up to 12.9\% for the
black-box backbones and by 32.9\% for LoGeR.

Our contributions are:
\begin{itemize}
    \item We show that backbone participation and observation use can be
    separated: a training-free framework passes only a subset of frames
    through a frozen backbone, yet uses every image and outputs a camera
    and dense geometry for every frame.
    \item A geometric relay that recovers the omitted frames by spatially
    balanced dual-anchor camera recovery and reliability-aware dense fusion.
    \item An evaluation on four backbones and with three token-level
    accelerators, and a study of how participation and point construction
    affect quality and cost.
\end{itemize}

\section{Related Work}
\label{sec:related_work}

\paragraph{Geometric optimization and feed-forward reconstruction.}
Classical reconstruction combines matching, camera estimation, triangulation,
and bundle adjustment to recover accurate structure~\cite{schonberger2016sfm,triggs2000bundle},
but can be costly and sensitive to correspondence errors and initialization.
Learned multi-view stereo estimates depth from known cameras~\cite{yao2018mvsnet,yao2019rmvsnet,chen2019pointmvsnet,gu2020casmvsnet,cheng2020ucsnet,wang2021patchmatchnet,ding2022transmvsnet}.
Pairwise pointmap prediction~\cite{wang2024dust3r,leroy2024mast3r} has expanded
to joint multi-view reconstruction~\cite{tang2025mvdust3rplus,cabon2025mustr,yang2025fast3r}.
Feed-forward models such as VGGT~\cite{wang2025vggt}, $\pi^3$~\cite{wang2026pi3}
and MapAnything~\cite{keetha2026mapanything} predict cameras and geometry in one pass,
but long sequences remain costly, and the predictions are not guaranteed
to be consistent under reprojection.
VGGT reports that unprojecting depth with the predicted cameras can be more
accurate than its point-map head; we observe the same trend in Chamfer error
on 7Scenes, but not in normal consistency (Fig.~\ref{fig:output_representation}).

\paragraph{Efficient computation and temporal reuse.}
Token learning~\cite{ryoo2021tokenlearner}, pruning~\cite{rao2021dynamicvit},
and merging~\cite{bolya2023tome} reduce transformer computation.
Existing reconstruction accelerators primarily reduce computation within
the network~\cite{shen2026fastvggt,chen2026come,wang2026flashvggt,tang2026spark3r}.
FastVGGT, Co-Me, and HTTM merge
tokens~\cite{shen2026fastvggt,chen2026come,wang2025httm}, while FasterVGGT and
SAF3R exploit sparse attention~\cite{wang2026blocksparse,deng2026saf3r}.
These methods make each frame cheaper, but still process every frame and
generally require access to model internals.
Temporal reuse offers another direction: Deep Feature Flow propagates
keyframe features through optical flow for video recognition~\cite{zhu2017deepfeatureflow},
while SAIL-Recon fine-tunes a scene-regression network to predict query
views from sparse anchor representations~\cite{deng2026sailrecon}.
Relay3R instead recovers omitted-frame outputs from frozen predictions
outside the network, without retraining. We exclude SAIL-Recon from our
acceleration comparisons because its fine-tuning changes the pretrained
reconstruction model.
Long sequences are also handled with spatial memory, recurrent state or
causal attention~\cite{wang2025spann3r,wang2025cut3r,lan2025stream3r,xu2026pas3r},
with hybrid memory in LoGeR~\cite{zhang2026loger}, or by aligning independently
reconstructed chunks~\cite{deng2025vggtlong}.

\paragraph{Frame selection and geometric recovery.}
Learned image matching~\cite{sarlin2020superglue,sun2021loftr,lindenberger2023lightglue}
and optical flow~\cite{teed2020raft,xu2022gmflow,huang2022flowformer}
provide image correspondences.
Keyframe selection is well established in SfM and
SLAM~\cite{schonberger2016sfm,murartal2015orbslam,engel2018dso,campos2021orbslam3},
and learned systems combine predictions with explicit geometric
optimization~\cite{teed2020deepv2d,teed2021droidslam,teed2023dpvo,zhang2023goslam,murai2025mast3rslam}.
Within feed-forward reconstruction, VGGT-SLAM selects keyframes to construct
and align submaps~\cite{maggio2025vggtslam}.
Keyframe-Based Feed-Forward Visual Odometry selects retained context while
still processing each incoming frame through VGGT~\cite{dai2026keyframevo}.
In contrast, Relay3R does not pass non-anchor frames through the backbone;
it uses them only for optical-flow correspondences.
Our contribution is this training-free recovery outside the model,
not keyframe selection or geometric solvers as such.

% Recover excess equation white space while preserving the template text grid.
\begingroup
\setlength{\abovedisplayskip}{4pt plus 1pt minus 1pt}
\setlength{\belowdisplayskip}{4pt plus 1pt minus 1pt}
\setlength{\abovedisplayshortskip}{0pt plus 2pt}
\setlength{\belowdisplayshortskip}{4pt plus 1pt minus 1pt}
\section{Method}
\label{sec:method}

\begin{figure*}[t!]
    \centering
    \includegraphics[width=0.99\textwidth,pagebox=cropbox]{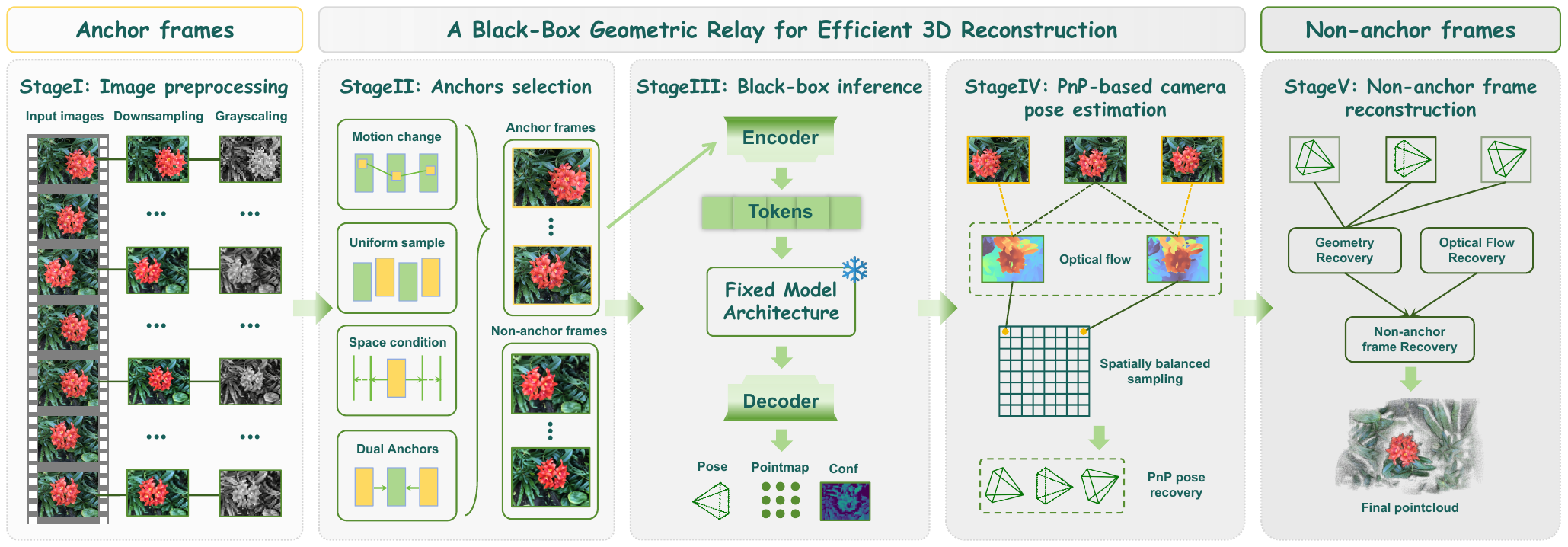}
    \caption{\textbf{Relay3R pipeline.} Low-resolution grayscale image changes
    guide anchor selection. Frozen backbone predictions support dual-anchor
    camera recovery with spatially balanced PnP, followed by reliability-aware
    dense geometry relay. 
    }
    \label{fig:pipeline}
\end{figure*}

\subsection{Backbone interface}
\label{sec:method_formulation}

For an RGB sequence $\mathcal{I}=\{I_i\}_{i=1}^{N}$, we select $K\leq N$ ordered
anchors $\mathcal{A}$ and invoke the reconstruction model $\mathcal{F}$ once in
global mode:
\begin{equation}
    \{\mathbf{T}_a,\mathbf{K}_a,\mathbf{G}_a,c_a\}_{a\in\mathcal{A}}
    =\mathcal{F}(\mathcal{I}_{\mathcal{A}}).
    \label{eq:black_box_forward}
\end{equation}
Here, $\mathbf{T}_a$, $\mathbf{K}_a$, $\mathbf{G}_a$, and optional $c_a$
denote the canonical camera-to-world pose, camera intrinsics, local geometry,
and confidence, respectively. $\mathcal{F}$ includes conversion to a common
coordinate and scale convention; anchor predictions are not modified afterwards.

VGGT~\cite{wang2025vggt}, $\pi^3$~\cite{wang2026pi3} and
MapAnything~\cite{keetha2026mapanything} are used as \emph{black boxes}: the
relay needs only the output cameras and geometry, with intrinsics that are
predicted or can be estimated (for $\pi^3$, assuming a pinhole camera with
a centred principal point). LoGeR~\cite{zhang2026loger} processes windows
with recurrent state, so we integrate the relay into its schedule through
a \emph{model-specific adapter}, not a black-box interface (details in the
supplement).

\subsection{Sparse anchor inference}
\label{sec:method_anchors}

\textbf{Motion-balanced selection.} We select anchors primarily for temporal
coverage, with small adjustments guided by image changes. We measure the
change between consecutive frames on normalized low-resolution grayscale
images $\bar I_i$, and accumulate it over the sequence:
\begin{equation}
    \begin{gathered}
        m_i=\tfrac12\bigl[D_{\mathrm{img}}(\bar I_{i-1},\bar I_i)
        +D_{\mathrm{grid}}(\bar I_{i-1},\bar I_i)\bigr], \\
        M_i=\frac{\sum_{j=2}^{i}m_j}{\sum_{j=2}^{N}m_j}.
    \end{gathered}
    \label{eq:cumulative_motion}
\end{equation}
Here, $D_{\mathrm{img}}$ is the mean absolute difference over the image and
$D_{\mathrm{grid}}$ is the median of the mean differences in a $4\times4$
grid of cells. The target position of each anchor is the midpoint between
its uniform-in-time position and the frame at the corresponding quantile
of $M_i$, at most two frames from the uniform position. Dynamic programming
then selects the anchors closest to these targets, subject to increasing
order, a minimum spacing and retention of the first and last frames, so
that every non-anchor frame lies between two anchors (details in the
supplement). Sequences with almost no image change use uniform spacing;
SSIM is not used for selection.
This adjustment refines uniform sampling without changing the backbone budget.

\textbf{Anchor budget.} The number of anchors $K$, or the participation
ratio $K/N$, is fixed before selection, which only decides which frames
are anchors. We choose $K$ to retain approximately 35\% of the input frames,
using $K=38/69/176/348$ for $N=100/200/500/1000$ with VGGT, and
correspondingly fewer for shorter sequences. The budget depends only on
the sequence length, not on the image content. All anchors are processed
in one backbone call.

\subsection{Dual-anchor camera relay}
\label{sec:method_camera_relay}

For a non-anchor image $I_t$ and its nearest bracketing anchors $I_l,I_r$,
frozen NeuFlow-v2~\cite{zhang2024neuflowv2} estimates target-to-anchor optical
flows, yielding correspondences
\begin{equation}
    \mathbf{q}_a(\mathbf{p})
    =\mathbf{p}+\mathbf{f}_{t\rightarrow a}(\mathbf{p}),
    \quad a\in\{l,r\}.
    \label{eq:target_anchor_flow}
\end{equation}
Anchor geometry then provides world-frame 2D--3D matches:
\begin{equation}
    \mathbf{X}^{a}_{w}(\mathbf{p})=\mathbf{T}_a\,
    \Pi^{-1}\!\bigl(\mathbf{q}_a(\mathbf{p}),\mathbf{G}_a,\mathbf{K}_a\bigr),
    \label{eq:anchor_world_point}
\end{equation}
where $\Pi^{-1}$ denotes depth back-projection or pointmap lookup. The
reliability of a match depends on the anchor confidence, on whether it
falls inside the image with positive depth, and on the depth-normalized
distance between the 3D points of the two anchors:
\begin{equation}
    d_{\mathrm{dual}}(\mathbf{p})
    =\frac{\|\mathbf{X}^{l}_{w}(\mathbf{p})-\mathbf{X}^{r}_{w}(\mathbf{p})\|_2}
    {\tfrac{1}{2}(|z_l(\mathbf{p})|+|z_r(\mathbf{p})|)+\epsilon},
    \label{eq:dual_anchor_discrepancy}
\end{equation}
where $z_a(\mathbf p)$ is the depth sampled from anchor $a\in\{l,r\}$ at
$\mathbf q_a(\mathbf p)$.

\textbf{Spatially balanced sampling.} To distribute matches over the image,
candidate pixels on a regular grid are filtered by validity, backbone
confidence and dual-anchor agreement, then ranked by agreement within each
cell of an $8\times8$ partition. We visit non-empty cells in round-robin
order, taking the best remaining match from each until up to 128 are
selected. Both anchors contribute to a single PnP problem.

EPnP~\cite{lepetit2009epnp} within RANSAC~\cite{fischler1981ransac} initializes
the target camera. Robust refinement then minimizes
\begin{equation}
    \begin{gathered}
        \widehat{\mathbf{T}}_t=\arg\min_{\mathbf{T}}
        \sum_j w_j\,\rho\!\bigl(r_j(\mathbf{T})\bigr), \\
        r_j(\mathbf{T})=\|\pi(\mathbf{K}_t,\mathbf{T}^{-1},\mathbf{X}_{w,j})
        -\mathbf{p}_j\|_2.
    \end{gathered}
    \label{eq:robust_pnp}
\end{equation}
Here, $\pi$ projects a world point with the inverse of the camera-to-world
pose $\mathbf T$, and $\rho$ is the Cauchy loss, with its scale set from the
median absolute deviation of the initial residuals. The sum runs over the
RANSAC inliers, with weights $w_j=0.5+0.5a_j$, where $a_j\in[0,1]$ decays
exponentially with the dual-anchor discrepancy (see the supplement).
Backbone confidence is used to select matches, not to weight them.
We interpolate $\mathbf K_t$ between anchors, and the pose if PnP fails.

\subsection{Reliability-aware dense geometry relay}
\label{sec:method_geometry_relay}

With $\widehat{\mathbf{T}}_t$ fixed, rigid transport provides geometry in
the target camera. Flow-aligned anchor depths supply local regularization
cues, applied through validity, confidence and agreement tests.

For a homogeneous sampled anchor-local point $\bar{\mathbf{x}}_a(\mathbf q_a)$
and target pixel $\bar{\mathbf p}$, rigid depth transport is
\begin{equation}
    \begin{gathered}
        \widetilde{\mathbf{x}}_t^a
        =[\widehat{\mathbf T}_t^{-1}\mathbf T_a
        \bar{\mathbf{x}}_a(\mathbf q_a)]_{1:3}, \\
        \mathbf g_t^a
        =\frac{[\widetilde{\mathbf{x}}_t^a]_z}
        {[\mathbf K_t^{-1}\bar{\mathbf p}]_z}\,
        \mathbf K_t^{-1}\bar{\mathbf p}.
    \end{gathered}
    \label{eq:target_camera_transport}
\end{equation}
The transformed point supplies target-camera depth, while the target pixel
fixes the viewing ray. We also sample
$z_a^{\mathrm F}=[\mathbf x_a(\mathbf q_a)]_z$ at each flow match.
These cues remain in their anchor-camera coordinates; their use as a local
regularizer assumes small inter-view changes in axial depth.
We retain samples only if the flow and sampled geometry are finite, the
match lies inside the anchor image, and depth is positive before and after
transport. Rigid estimates must also reproject inside the anchor image
with positive depth.

We combine valid rigid estimates using temporal and confidence weights.
Where they indicate different surfaces, we retain the more strongly
supported one. Boundary-aware upsampling and filling gaps from nearby
valid geometry yield the target-depth estimate $z^{\mathrm R}$. At valid
pixels, the temporal blend of the anchor-depth cues regularizes it in log
space:
\begin{equation}
    z_t=(z^{\mathrm R})^{1-\alpha_t}
        \bigl(\lambda_l z_l^{\mathrm F}
        +\lambda_r z_r^{\mathrm F}\bigr)^{\alpha_t}.
    \label{eq:flow_rigid_depth_fusion}
\end{equation}
Here, $\lambda_l=(r-t)/(r-l)$ and $\lambda_r=1-\lambda_l$ weight the anchors
by their temporal proximity. The gated sigmoid weight $\alpha_t\in[0,1]$
depends on the relative difference between the anchor-depth cue and the
rigid estimate. The cue contributes only when both matches are valid and the
anchor-depth and photometric checks pass; otherwise the rigid estimate
is unchanged. The weights, gates and thresholds are given in the supplement.

\textbf{Log-depth regularization.} A bounded update further regularizes
$z_t$ using the same anchor-depth cues $z_l^{\mathrm F},z_r^{\mathrm F}$.
Valid positive depths are updated as
\begin{equation}
    \widehat z_t=z_t\exp\!\left[
    g_t\eta_t\,\operatorname{clip}(\Delta_t,-\tau,\tau)\right].
    \label{eq:robust_log_depth_relay}
\end{equation}
The correction is
$\Delta_t=\operatorname{median}(\log z_t,\log z_l^{\mathrm F},\log z_r^{\mathrm F})-\log z_t$,
clipped to $[-\tau,\tau]$ and scaled by the blending weight $\eta_t$.
The gate $g_t$ enables the update only at valid pixels with sufficient
photometric and anchor agreement and a non-negligible correction; all
other pixels are unchanged.

\subsection{Complexity and memory}
\label{sec:method_complexity}

Let $\mathcal{C}_{\mathcal{F}}(K)$ denote backbone inference on $K$ anchors,
$\mathcal{C}_{\mathrm{flow}}$ the cost of one directed flow pair, and
$\mathcal{C}_{\mathrm{PnP}}$ that of one PnP solve with 128 matches. The
total cost in global mode is
\begin{equation}
    \mathcal{C}_{\mathrm{Relay3R}}
    =\!\mathcal{C}_{\mathcal{F}}(K)
    +(N-K)\bigl(2\mathcal{C}_{\mathrm{flow}}+\mathcal{C}_{\mathrm{PnP}}\bigr)
    +\mathcal{O}(NHW),
    \label{eq:relay_complexity}
\end{equation}
where the last term covers correspondence construction and the dense relay.
With $K\approx0.35N$, the backbone processes a sequence about three times
shorter, while the other terms are linear in $N$.

Memory consists of the backbone memory $M_{\mathcal{F}}(K)$ and of buffers
that are linear in the sequence length: $\mathcal{O}(KHW)$ for anchor
geometry, $\mathcal{O}((N-K)HW)$ for correspondences and $\mathcal{O}(NHW)$
for inputs and outputs. Non-anchor frames can optionally be processed in
chunks of $B$ frames, which bounds the working memory of the dense relay
by $\mathcal{O}(BHW)$; the stored flows, matches and outputs still grow
with the sequence length.

\endgroup

\section{Experiments}
\label{sec:experiments}

\subsection{Acceleration across reconstruction backbones}
\label{sec:experiments_scannet_pose}

We apply Relay3R to VGGT~\cite{wang2025vggt}, $\pi^3$~\cite{wang2026pi3}
and MapAnything~\cite{keetha2026mapanything} as black boxes, and to
LoGeR~\cite{zhang2026loger} through its adapter
(Sec.~\ref{sec:method_formulation}).

We evaluate on ScanNet~\cite{dai2017scannet} sequences of at most 200 frames.
Each backbone is run with and without Relay3R under identical preprocessing
and evaluation.
After Sim(3) alignment~\cite{umeyama1991least}, we macro-average absolute trajectory error (ATE),
relative translation error (RPE-$t$), and relative rotation error (RPE-$R$)
over adjacent sampled frames. ATE/RPE-$t$ are in metres and RPE-$R$ in
degrees. Time is the mean inference time per sequence and memory the peak
GPU allocation. Light-blue rows mark Relay3R in all tables.

\begin{table*}[!t]
    \centering
    \caption{ScanNet pose and efficiency. Bold: better within each pair.
    ATE/RPE-$t$: m; RPE-$R$: degrees. Pose errors use the full evaluation
    split; efficiency is measured on one RTX 3090.
    Relay3R time and peak memory include optical-flow estimation. LoGeR
    uses a model-specific adapter; the other backbones are black boxes.}
    \label{tab:scannet200_backbone_acceleration}
    \footnotesize
    \setlength{\tabcolsep}{3pt}
    \begin{relaytabular}{\textwidth}{9}{llccccccc}
        \toprule
        Backbone & Inference
        & ATE $\downarrow$
        & RPE-$t$ $\downarrow$
        & RPE-$R$ $\downarrow$
        & Time (s) $\downarrow$
        & Speedup $\uparrow$
        & Memory (GiB) $\downarrow$
        & Saving $\uparrow$ \\
        \midrule
        VGGT & Full
        & 0.0510 & 0.0208 & \textbf{0.4735}
        & 78.25 & 1.00$\times$ & 17.97 & 0.0\% \\
        \rowcolor{relayblue}
        VGGT & + Relay3R
        & \textbf{0.0493} & \textbf{0.0180} & 0.4789
        & \textbf{16.19} & \textbf{4.83$\times$} & \textbf{10.61} & \textbf{41.0\%} \\
        \cmidrule(lr){1-9}
        $\pi^3$ & Full
        & \textbf{0.0469} & \textbf{0.0146} & \textbf{0.3911}
        & 85.22 & 1.00$\times$ & 13.46 & 0.0\% \\
        \rowcolor{relayblue}
        $\pi^3$ & + Relay3R
        & 0.0471 & 0.0156 & 0.4416
        & \textbf{17.04} & \textbf{5.00$\times$}
        & \textbf{9.23} & \textbf{31.4\%} \\
        \cmidrule(lr){1-9}
        MapAnything & Full
        & \textbf{0.0793} & 0.0304 & \textbf{0.8046}
        & 45.39 & 1.00$\times$ & 22.06 & 0.0\% \\
        \rowcolor{relayblue}
        MapAnything & + Relay3R
        & 0.0795 & \textbf{0.0293} & 0.8888
        & \textbf{12.12} & \textbf{3.74$\times$}
        & \textbf{11.82} & \textbf{46.4\%} \\
        \cmidrule(lr){1-9}
        LoGeR & Full
        & \textbf{0.0553} & \textbf{0.0148} & \textbf{0.4290}
        & 40.94 & 1.00$\times$ & 14.58 & 0.0\% \\
        \rowcolor{relayblue}
        LoGeR & + Relay3R
        & 0.0564 & 0.0195 & 0.5703
        & \textbf{13.82} & \textbf{2.96$\times$}
        & \textbf{10.08} & \textbf{30.9\%} \\
        \bottomrule
    \end{relaytabular}
\end{table*}

The input resolution follows each model's requirements: VGGT and
MapAnything use $518\times392$, while $\pi^3$ and LoGeR use $574\times434$.

Relay3R speeds up VGGT, $\pi^3$, MapAnything and LoGeR by
$4.83\times$, $5.00\times$, $3.74\times$ and $2.96\times$,
and reduces their peak memory by 30.9--46.4\%
(Tab.~\ref{tab:scannet200_backbone_acceleration}).
ATE is nearly unchanged across backbones. VGGT improves ATE and
RPE-$t$, but RPE-$R$ rises by 1.1\%, compared with 12.9\% for $\pi^3$
and 10.5\% for MapAnything. LoGeR's 32.9\% increase is the largest,
showing a higher accuracy cost for windowed integration.

\subsection{Comparison with existing acceleration methods}
\label{sec:experiments_7scenes_reconstruction}

We next compare Relay3R, applied to VGGT, with three accelerators that
modify VGGT internally: FastVGGT~\cite{shen2026fastvggt},
FasterVGGT~\cite{wang2026blocksparse} and Co-Me~\cite{chen2026come}.

\paragraph{Quantitative reconstruction comparison.}
On the 7Scenes test split~\cite{shotton2013scene}, all methods built on the
same backbone use the same frames and evaluation protocol.
Metrics are sequence means of accuracy (Acc.), completion
(Comp.), their symmetric mean (Chamfer), and normal consistency (NC).
Distances are in metres. The reference geometry is built from the dataset's
depth maps and camera poses, not from an independent surface scan.
Table~\ref{tab:7scenes_vggt_reconstruction} reports the VGGT family at 100,
200 and 500 frames on an RTX 3090 (24\,GB), and at 500 and 1,000 frames on
an RTX PRO 6000 Blackwell (96\,GB); FPS excludes metric computation.
The $\pi^3$-family results are in the supplement.
VGGT uses its point-map head. VGGT (D+C) uses all frames but constructs
points from predicted depth and cameras, providing a full-frame control
for Relay3R's unprojection-based geometry.
Figure~\ref{fig:output_representation} separately examines point construction
and frame participation.
\begin{table}[!htbp]
        \centering
        \caption{7Scenes reconstruction: VGGT family. D+C: depth--camera unprojection. Bold/underline: best/second per GPU and frame cap. CD: Chamfer; memory: GiB.}
        \label{tab:7scenes_vggt_reconstruction}
        \footnotesize
        \setlength{\tabcolsep}{0.8pt}
        \renewcommand{\arraystretch}{1.0}
        \begin{relaytabular}{\linewidth}{8}{rlcccccc}
            \toprule
            $N$ & Method & Acc.$\downarrow$ & Comp.$\downarrow$ & CD$\downarrow$
            & NC$\uparrow$ & FPS$\uparrow$ & Mem.$\downarrow$ \\
            \midrule
\multicolumn{8}{c}{\textbf{RTX 3090 (24\,GB)}} \\
            \cmidrule(lr){1-8}
            100 & VGGT & \textbf{0.01597} & 0.02250 & \textbf{0.01924} & 0.5594 & 4.35 & 11.33 \\
             & VGGT (D+C) & 0.01904 & 0.02299 & 0.02101 & 0.5570 & 3.89 & 11.33 \\
             & FastVGGT & 0.01906 & 0.02208 & 0.02057 & 0.5593 & 4.59 & \textbf{8.31} \\
             & FasterVGGT & 0.01965 & \underline{0.02186} & 0.02075 & \underline{0.5613} & 7.10 & 10.72 \\
             & Co-Me & 0.02694 & 0.02828 & 0.02761 & 0.5578 & \textbf{10.24} & 9.82 \\
             \rowcolor{relayblue}
             & Relay3R & \underline{0.01891} & \textbf{0.02167} & \underline{0.02029} & \textbf{0.5621} & \underline{8.28} & \underline{8.48} \\
            \midrule
            200 & VGGT & \textbf{0.01545} & 0.02031 & 0.01788 & 0.5395 & 2.57 & 17.96 \\
             & VGGT (D+C) & 0.01753 & 0.01748 & 0.01750 & 0.5393 & 2.44 & 17.97 \\
             & FastVGGT & \underline{0.01713} & \underline{0.01637} & \underline{0.01675} & 0.5428 & 5.27 & \underline{14.46} \\
             & FasterVGGT & 0.01834 & 0.01664 & 0.01749 & \textbf{0.5447} & 6.99 & 17.40 \\
             & Co-Me & 0.02666 & 0.02365 & 0.02516 & 0.5412 & \underline{7.21} & 15.65 \\
             \rowcolor{relayblue}
             & Relay3R & 0.01726 & \textbf{0.01613} & \textbf{0.01670} & \underline{0.5430} & \textbf{7.98} & \textbf{10.58} \\
            \midrule
            500 & VGGT & -- & -- & -- & -- & -- & OOM \\
             & VGGT (D+C) & -- & -- & -- & -- & -- & OOM \\
             & FastVGGT & -- & -- & -- & -- & -- & OOM \\
             & FasterVGGT & -- & -- & -- & -- & -- & OOM \\
             & Co-Me & -- & -- & -- & -- & -- & OOM \\
             \rowcolor{relayblue}
             & Relay3R & \textbf{0.01727} & \textbf{0.01857} & \textbf{0.01792} & \textbf{0.5223} & \textbf{5.43} & \textbf{19.04} \\
            \midrule
\multicolumn{8}{c}{\textbf{RTX PRO 6000 Blackwell (96\,GB)}} \\
            \cmidrule(lr){1-8}
            500 & VGGT & \textbf{0.01615} & 0.02551 & 0.02083 & 0.5221 & 5.70 & 37.89 \\
             & VGGT (D+C) & 0.01790 & 0.01945 & 0.01867 & 0.5213 & 5.36 & 37.89 \\
             & FastVGGT & 0.01771 & \underline{0.01871} & \underline{0.01821} & 0.5221 & 12.47 & \underline{32.91} \\
             & FasterVGGT & 0.01938 & 0.01923 & 0.01930 & \textbf{0.5242} & 10.53 & 40.63 \\
             & Co-Me & 0.02654 & 0.02442 & 0.02548 & 0.5226 & \underline{15.54} & 33.11 \\
             \rowcolor{relayblue}
             & Relay3R & \underline{0.01728} & \textbf{0.01859} & \textbf{0.01793} & \underline{0.5228} & \textbf{26.67} & \textbf{19.08} \\
            \midrule
            1000 & VGGT & 0.02277 & 0.02443 & 0.02360 & \textbf{0.5165} & 3.15 & 71.07 \\
             & VGGT (D+C) & 0.02698 & 0.01758 & 0.02228 & 0.5150 & 2.97 & 71.07 \\
             & FastVGGT & \underline{0.01664} & \textbf{0.01646} & \textbf{0.01655} & 0.5152 & \underline{9.62} & 63.64 \\
             & FasterVGGT & -- & -- & -- & -- & -- & OOM \\
             & Co-Me & 0.06092 & 0.03795 & 0.04943 & \underline{0.5161} & 9.26 & \underline{62.21} \\
             \rowcolor{relayblue}
             & Relay3R & \textbf{0.01623} & \underline{0.01737} & \underline{0.01680} & 0.5158 & \textbf{18.61} & \textbf{33.36} \\
            \bottomrule
        \end{relaytabular}
    \par\smallskip
    \parbox{\linewidth}{\scriptsize OOM: out of memory. D+C times include unprojection; native VGGT (100/200) times are forward-only. Hardware/timing blocks are not pooled.}
\end{table}

\begin{table*}[!t]
    \centering
    \caption{Relay3R combined with internal accelerators on NeuralRGBD (200 frames).
    Bold: better within each pair. Speedup: relative to full VGGT.
    Time and memory are measured on a common subset on one RTX 3090;
    distances are in metres.}
    \label{tab:neuralrgbd_accelerator_composition}
    \footnotesize
    \setlength{\tabcolsep}{3pt}
    \begin{relaytabular}{\textwidth}{9}{llccccccc}
        \toprule
        Method & Input
        & Acc. $\downarrow$ & Comp. $\downarrow$ & Chamfer $\downarrow$
        & NC $\uparrow$ & Time (s) $\downarrow$
        & Speedup $\uparrow$ & Memory (GiB) $\downarrow$ \\
        \midrule
        Full VGGT & $518\times392$
        & 0.01065 & 0.01315 & 0.01190 & 0.52169
        & 75.63 & 1.00$\times$ & 17.97 \\
        \cmidrule(lr){1-9}
        FastVGGT & $518\times392$
        & \textbf{0.01260} & \textbf{0.01208} & \textbf{0.01234} & 0.51736
        & 26.98 & 2.80$\times$ & 14.70 \\
        \rowcolor{relayblue}
        FastVGGT + Relay3R & $518\times392$
        & 0.01407 & 0.01212 & 0.01310 & \textbf{0.52231}
        & \textbf{9.82} & \textbf{7.70$\times$} & \textbf{8.08} \\
        \cmidrule(lr){1-9}
        FasterVGGT & $518\times392$
        & \textbf{0.01725} & 0.01321 & \textbf{0.01523} & 0.52224
        & 28.73 & 2.63$\times$ & 17.40 \\
        \rowcolor{relayblue}
        FasterVGGT + Relay3R & $518\times392$
        & 0.01840 & \textbf{0.01311} & 0.01575 & \textbf{0.52338}
        & \textbf{9.45} & \textbf{8.01$\times$} & \textbf{10.24} \\
        \cmidrule(lr){1-9}
        Co-Me & $504\times378$
        & 0.05501 & \textbf{0.02005} & 0.03753 & 0.53592
        & 27.88 & 2.71$\times$ & 15.65 \\
        \rowcolor{relayblue}
        Co-Me + Relay3R & $504\times378$
        & \textbf{0.05359} & 0.02038 & \textbf{0.03699} & \textbf{0.53787}
        & \textbf{8.54} & \textbf{8.86$\times$} & \textbf{9.55} \\
        \bottomrule
    \end{relaytabular}
\end{table*}

\begin{table*}[!t]
    \centering
    \caption{Ablation of the camera-recovery components on ScanNet and TUM
    (at most 200 frames per sequence).
    $\checkmark$: enabled; blank: replaced by the control.
    Bold: best, including ties at the displayed precision. ATE/RPE-$t$: metres;
    RPE-$R$: degrees.}
    \label{tab:relay3r_core_ablation}
    \footnotesize
    \setlength{\tabcolsep}{3pt}
    \begin{relaytabular}{\textwidth}{9}{ccccccccc}
        \toprule
        & & & \multicolumn{3}{c}{ScanNet}
        & \multicolumn{3}{c}{TUM} \\
        \cmidrule(lr){4-6}\cmidrule(lr){7-9}
        \shortstack{Motion-balanced\\anchors}
        & \shortstack{Dual-anchor\\camera recovery}
        & \shortstack{Spatially balanced\\sampling}
        & ATE $\downarrow$ & RPE-$t$ $\downarrow$
        & RPE-$R$ $\downarrow$ & ATE $\downarrow$ & RPE-$t$ $\downarrow$
        & RPE-$R$ $\downarrow$ \\
        \midrule
          &   &   & 0.04925 & 0.02023 & 0.55822
        & 0.01389 & 0.01373 & 0.35137 \\
          &   & $\checkmark$ & 0.04912 & 0.01970 & 0.52526
        & 0.01320 & 0.01182 & 0.29831 \\
          & $\checkmark$ &   & 0.04915 & 0.01921 & 0.51103
        & 0.01244 & 0.00912 & 0.28742 \\
          & $\checkmark$ & $\checkmark$ & \textbf{0.04887} & \textbf{0.01799} & 0.48070
        & 0.01237 & 0.00919 & 0.27945 \\
        $\checkmark$ &   &   & 0.04971 & 0.02018 & 0.55221
        & 0.01400 & 0.01378 & 0.35136 \\
        $\checkmark$ &   & $\checkmark$ & 0.04956 & 0.01962 & 0.52534
        & 0.01298 & 0.01141 & 0.29319 \\
        $\checkmark$ & $\checkmark$ &   & 0.04955 & 0.01931 & 0.51298
        & 0.01223 & \textbf{0.00900} & 0.28646 \\
        \rowcolor{relayblue}
        $\checkmark$ & $\checkmark$ & $\checkmark$ & 0.04933 & \textbf{0.01799} & \textbf{0.47886}
        & \textbf{0.01220} & 0.00920 & \textbf{0.27740} \\
        \bottomrule
    \end{relaytabular}
\end{table*}

On the RTX 3090, Relay3R has the lowest completion and Chamfer errors,
highest throughput and lowest memory use at 200 frames, and alone completes
the 500-frame evaluation. On Blackwell, it is fastest and most
memory-efficient at both lengths: Chamfer is lowest at 500 frames and
1.5\% higher than FastVGGT at 1,000 frames, with $1.93\times$ the throughput.

\begin{figure*}[!t]
    \centering
    \includegraphics[width=0.80\textwidth]{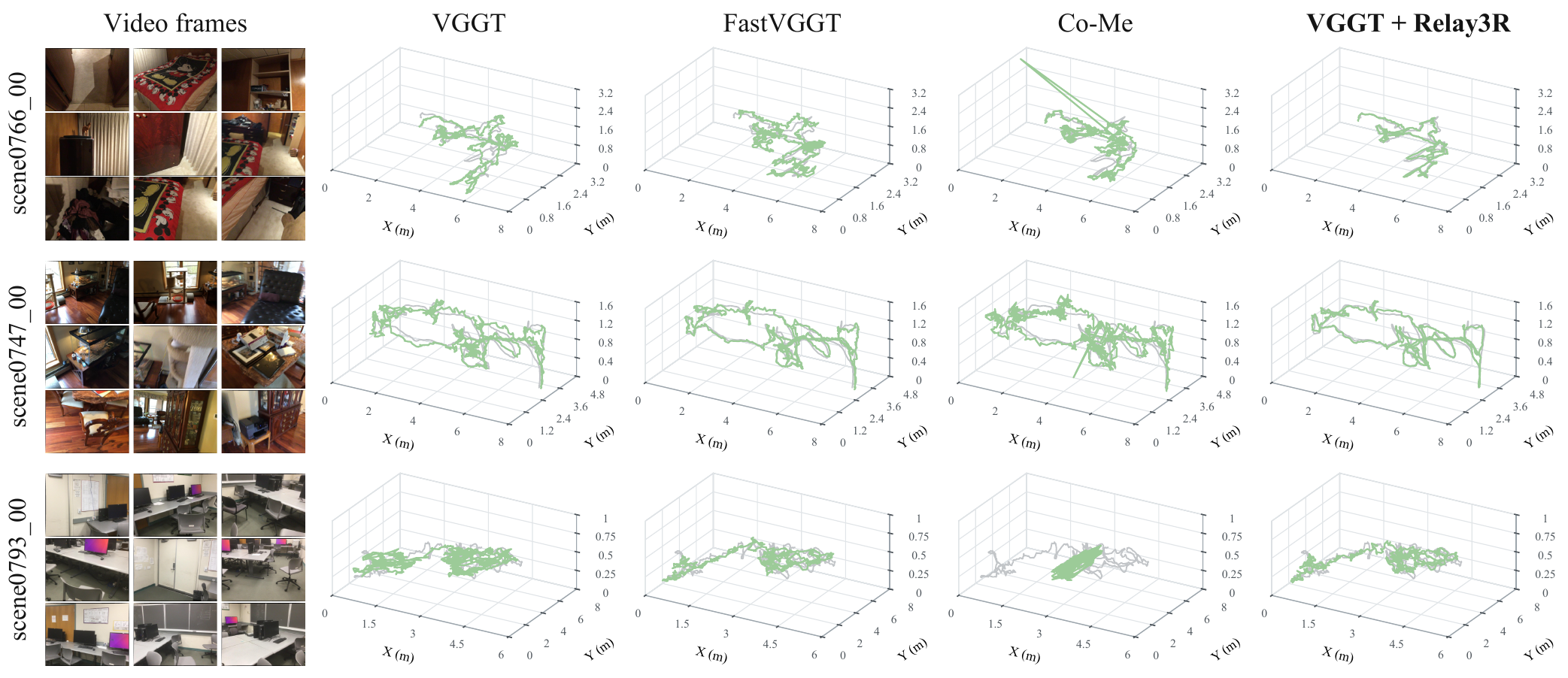}
    \caption{\textbf{VGGT-family trajectories on ScanNet.}
    Rows show selected 1,000-frame sequences with sampled RGB views;
    columns compare VGGT, FastVGGT, Co-Me, and VGGT + Relay3R.
    Predictions (light green) are Sim(3)-aligned to ground truth (gray),
    with trajectories shifted to a common scene origin.
    Panels in a row share axis ranges (metres); the three axes
    are scaled independently for visibility.}
    \label{fig:scannet_long_trajectories}
\end{figure*}

\begin{figure*}[!t]
    \centering
    \includegraphics[width=0.80\textwidth,clip]{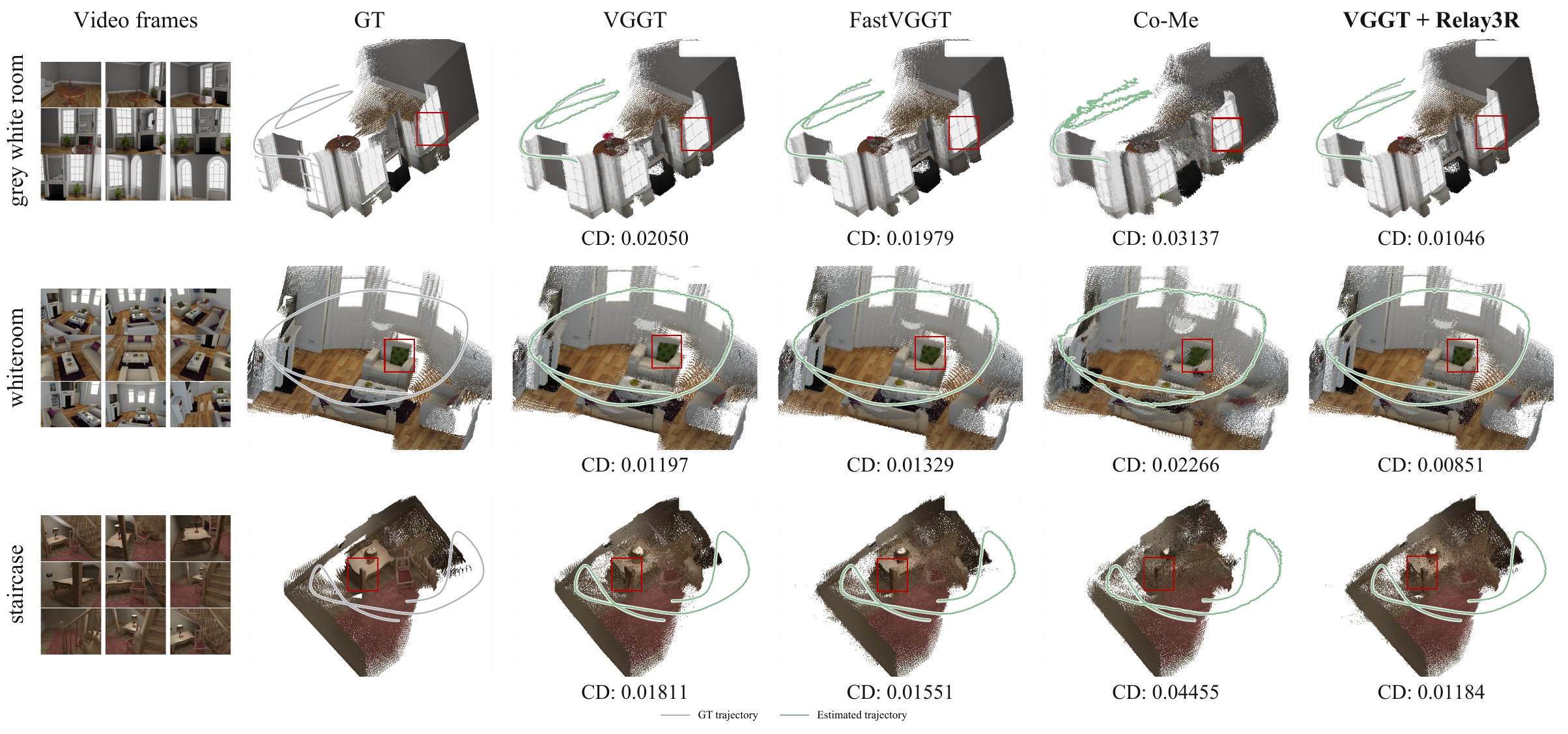}
    \caption{\textbf{Long-sequence reconstruction on NeuralRGBD.}
    Rows show 1,000-frame sequences: input frames, reference geometry (GT)
    and four methods. The reference uses dataset depths and camera poses.
    Gray/green curves mark reference/predicted camera paths; red boxes mark
    the same region per row. CD is the sequence Chamfer error, after aligning
    each prediction to the reference by one similarity transform.}
    \label{fig:neuralrgbd_long_reconstruction}
\end{figure*}

\paragraph{Qualitative pose and reconstruction comparisons.}
Figure~\ref{fig:scannet_long_trajectories} compares VGGT-family methods on
selected 1,000-frame ScanNet trajectories.
Figure~\ref{fig:neuralrgbd_long_reconstruction} shows selected
1,000-frame NeuralRGBD~\cite{azinovic2022neuralrgbd} sequences.
In the three scenes shown, the Chamfer error of Relay3R is
47.2\%, 29.0\% and 23.7\% lower than that of the best baseline.

\subsection{Complementarity with existing accelerators}
\label{sec:experiments_accelerator_composition}

We combine Relay3R with FastVGGT, FasterVGGT and Co-Me on the first 200
frames of each NeuralRGBD sequence, using the same reference geometry,
to test complementarity with internal acceleration. Inputs are
$518\times392$, except for Co-Me,
whose $3\times3$ patch grouping needs a patch grid divisible by three;
for it we use $504\times378$ and resize the predictions to the common
evaluation grid. Timings on one RTX 3090 cover the backbone forward pass
and the geometric relay, including optical-flow estimation; they exclude
decoding, data transfer and metric computation, and are not end-to-end.
Reported peak memory also includes the optical-flow model and its working
buffers.

Adding Relay3R makes each accelerator a further $2.75$--$3.26\times$ faster
and reduces its memory by 39.0--45.0\%
(Tab.~\ref{tab:neuralrgbd_accelerator_composition}, where the speedup column
is relative to full VGGT). NC improves in all three pairs. The Chamfer error
decreases by 1.45\% for Co-Me, although its completion worsens, and increases
by 6.2\% and 3.4\% for FastVGGT and FasterVGGT. Frame-level and token-level
acceleration are thus complementary in cost, with a small, metric-dependent
effect on quality.

\subsection{Ablation studies}
\label{sec:experiments_ablation}

\begin{figure*}[!t]
    \centering
    \includegraphics[width=0.80\textwidth]{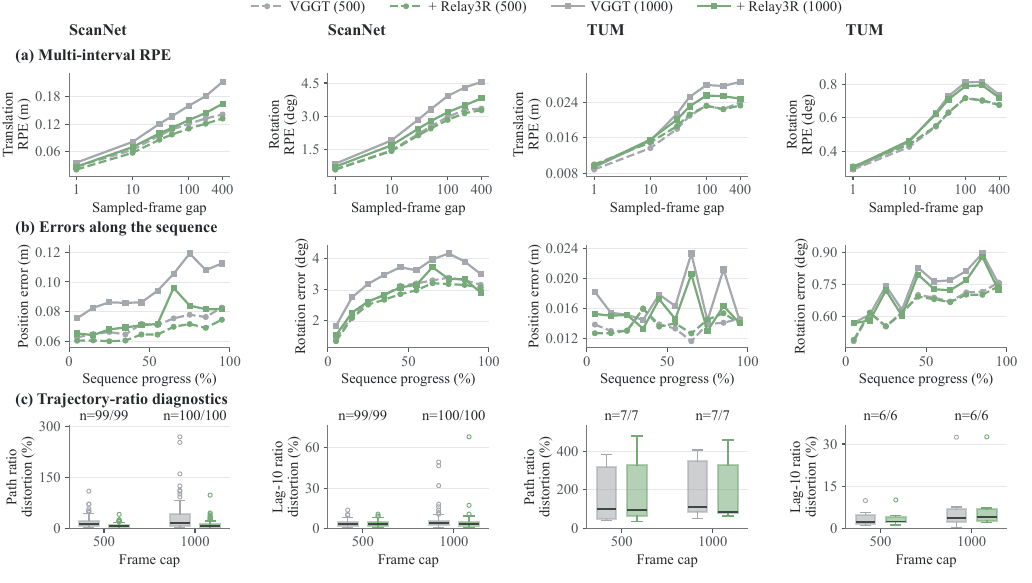}
    \caption{\textbf{Long-range camera-trajectory diagnostics.}
    (a) Multi-interval RPE; (b) position/first-relative rotation errors in ten
    progress bins; (c) per-sequence mean absolute trajectory-ratio distortion
    over complete 100-frame windows, sensitive to jitter, shape and scale.
    Frame caps: 500 and 1,000; $n$ counts eligible sequences for each measure.
    No outliers are removed.}
    \label{fig:long_consistency}
\end{figure*}

\begin{table}[!htbp]
    \centering
    \caption{Geometric recovery on 7Scenes: 18 sequences, 200 frames,
    $K=69$, $518\times392$. Both dual-anchor variants share camera estimates.
    All rows use spatially balanced sampling. Distances: m; NC: unitless.
    Bold/underline: best/second.}
    \label{tab:geometric_recovery}
    \footnotesize
    \begin{relaytabular}{\linewidth}{5}{lcccc}
        \toprule
        Method & Acc.$\downarrow$ & Comp.$\downarrow$ & CD$\downarrow$ & NC$\uparrow$ \\
        \midrule
        Single-anchor propagation & \textbf{0.01724} & \underline{0.01800} & \underline{0.01762} & \underline{0.54082} \\
        Plain dual-anchor fusion & 0.01755 & 0.01834 & 0.01795 & 0.53928 \\
        \rowcolor{relayblue}
        Relay3R & \underline{0.01726} & \textbf{0.01613} & \textbf{0.01670} & \textbf{0.54301} \\
        \bottomrule
    \end{relaytabular}
\end{table}

\paragraph{Participation budget.}
In Fig.~\ref{fig:frame_participation_diagnostics}(c,d), anchors are selected
on NeuralRGBD with uniform strides of 1, 2, 4, 8 and 20, always keeping the
last frame ($K=200/101/51/26/11$), and all 200 frames are reconstructed with
depth--camera unprojection. Fewer anchors reduce time at the cost of
accuracy, while peak memory is lowest at $K=51$, reflecting the balance
between backbone memory and relay buffers that grow with $N-K$
(Sec.~\ref{sec:method_complexity}).

\paragraph{Geometric recovery.}
With all other components fixed (200 frames, $K=69$), we compare
propagation from a single anchor, a plain
dual-anchor fusion, and the full Relay3R. Two anchors instead of one reduce
the translation and rotation RPE on ScanNet by 8.31\% and 8.85\%, but plain
dual-anchor fusion worsens the 7Scenes Chamfer error by 1.86\% relative to
single-anchor propagation (Tab.~\ref{tab:geometric_recovery}).
With the same cameras, our reliability-aware fusion lowers the completion
and Chamfer errors by 12.03\% and 6.96\% relative to plain fusion, on every
sequence. This gain comes from the reliability, discontinuity and hole-filling
rules together; implementation details are provided in the supplement.
Accuracy remains slightly worse than with a single anchor.

\paragraph{Camera-recovery components.}
Table~\ref{tab:relay3r_core_ablation} toggles three components on ScanNet
and TUM~\cite{sturm2012tum}: motion-balanced anchors (otherwise uniform),
dual-anchor camera recovery (otherwise nearest-anchor PnP), and spatially
balanced sampling (otherwise the 128 best-ranked matches in the whole image).
The backbone and robust PnP are unchanged, with $K=69$ at 200 frames
(39/68 for the 108/192-frame ScanNet clips); only the camera recovery differs
between rows.

Dual-anchor recovery reduces every error in every matched comparison.
Spatially balanced sampling improves ATE and rotation error, but slightly
worsens the TUM translation error when combined with dual anchors.
Uniform anchors give the lowest ScanNet ATE; full Relay3R has the lowest
TUM ATE and rotation error on both datasets.

\paragraph{Long-range trajectory consistency.}
Non-anchor cameras are recovered locally, so we check that errors do not
accumulate, comparing VGGT with and without Relay3R on ScanNet and TUM
sequences of up to 500 and 1,000 frames (Fig.~\ref{fig:long_consistency}).
All intervals share one global Sim(3) alignment per trajectory, without
local realignment. On ScanNet at 1,000 frames, Relay3R lowers the translation
and rotation RPE at a gap of 100
frames by 19.51\% and 18.65\%, and the mean ATE over 100-frame segments
from 0.09557 to 0.07588\,m. On TUM at 1,000 frames, ATE improves by
10.71\%, but the adjacent-frame RPE-$t$ and RPE-$R$ rise by 2.45\% and
3.26\%, and the lag-10 ratio distortion from 8.30\% to 8.86\%.

On 200-frame ScanNet sequences, Relay3R lowers ATE by 7.9--38.2\% versus pose
interpolation at $K=10/20/25$, while interpolation has lower translation RPE.
Both rules share anchor cameras from the same backbone forward pass.
The supplement reports full comparisons and anchor-budget, resolution and
stage-wise runtime/memory studies.

\raggedbottom
\section{Conclusion}
\label{sec:conclusion}

We asked whether every frame of a video must pass through a feed-forward reconstruction backbone. Relay3R shows that it need not: a frozen backbone reconstructs about a third of the frames, and the cameras and dense geometry of the others are recovered from optical flow, so that every frame is still observed. This lowers time and memory across four backbones, increasingly so for longer sequences, and adds to the gains of token-level accelerators. The cost is a higher relative rotation error on some backbones.

\paragraph{Limitations.}
\looseness=-1 % Compact line breaking; wording and font size are unchanged.

Relay3R assumes an ordered video of a static scene and depends on reliable optical flow. Fast motion, occlusion and low texture can degrade the recovered cameras and geometry, and such sequences may need more anchors. Processing non-anchor frames in chunks bounds the working memory of the relay, but the stored outputs still grow with the sequence length.

% Keep pending main-paper floats before References, but let References flow
% directly after Conclusion without forcing an empty page break.
\FloatBarrier
\flushbottom
{
    \small
    \bibliographystyle{ieeenat_fullname}
    \bibliography{main}
}

% =========================================================================
% Merged Supplementary Material (Appendices A--O)
% Restores exact standalone supplementary.tex spacing, float parameters,
% paragraph spacing, and numbering so every page matches supplementary.pdf.
% =========================================================================
\FloatBarrier
\clearpage
\flushbottom

% Restore standard article.cls \paragraph definition verbatim.
\makeatletter
\renewcommand{\paragraph}{\@startsection{paragraph}{4}{\z@}%
  {3.25ex \@plus1ex \@minus.2ex}%
  {-1em}%
  {\normalfont\normalsize\bfseries}}
\makeatother

% Restore exact standalone supplementary.tex float and caption settings.
\renewcommand{\dbltopfraction}{0.92}
\renewcommand{\topfraction}{0.92}
\renewcommand{\textfraction}{0.05}
\renewcommand{\dblfloatpagefraction}{0.95}
\setlength{\textfloatsep}{\relaySuppTextfloatsep}
\setlength{\floatsep}{\relaySuppFloatsep}
\setlength{\dblfloatsep}{9pt plus 2pt minus 2pt}
\setlength{\dbltextfloatsep}{11pt plus 2pt minus 2pt}
\captionsetup{skip=\relaySuppCaptionSkip}

% Reset supplementary counters to match standalone supplementary.pdf (1, 2, ...)
% without widening captions or algorithm lines, while keeping distinct hyperref
% anchors so PDF links never collide with the main paper.
\setcounter{figure}{0}
\setcounter{table}{0}
\setcounter{equation}{0}
\setcounter{algorithm}{0}
\providecommand{\theHfigure}{}
\providecommand{\theHtable}{}
\providecommand{\theHequation}{}
\providecommand{\theHalgorithm}{}
\renewcommand{\theHfigure}{supp.\arabic{figure}}
\renewcommand{\theHtable}{supp.\arabic{table}}
\renewcommand{\theHequation}{supp.\arabic{equation}}
\renewcommand{\theHalgorithm}{supp.\arabic{algorithm}}

\twocolumn[{%
    \begin{center}
        \Large
        \textbf{\thetitle}\\
        \vspace{0.5em}Supplementary Material\\
        \vspace{1.0em}
    \end{center}
    \noindent
\begin{minipage}{\textwidth}
    \centering
    \captionsetup{hypcap=false}
    \includegraphics[width=0.86\textwidth,pagebox=cropbox]{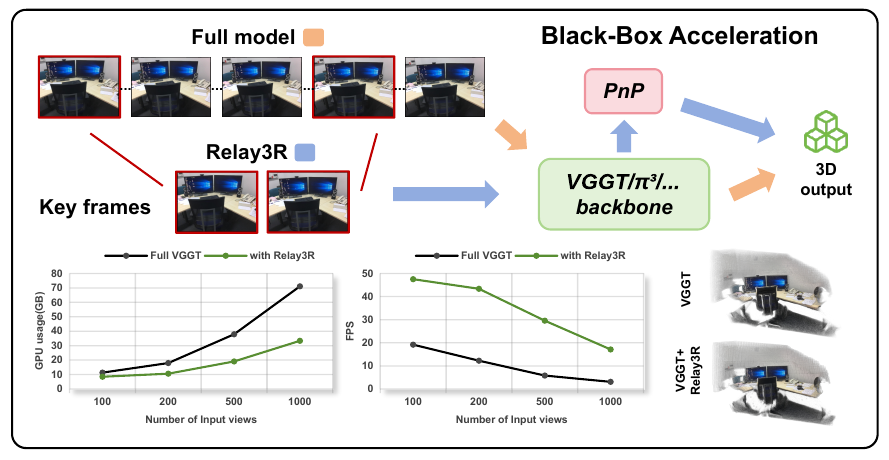}
    \captionof{figure}{\textbf{Conceptual overview and sequence-length scaling.}
    \textbf{Top:} Unlike full-frame inference, which passes every image through the reconstruction backbone, Relay3R sends only selected anchor frames (keyframes) into the frozen backbone and recovers camera poses and dense 3D geometry for all remaining frames outside the model.
    \textbf{Bottom:} Controlled sequence-length scaling on nested 100-, 200-, 500-, and 1,000-frame prefixes of ScanNet \texttt{scene0711\_00} at $518\times 392$ on one RTX PRO 6000 Blackwell GPU. Throughput (FPS) is computed from the mean inference time over three repeated runs, including input transfer and CPU pose conversion; peak GPU allocation is measured in GiB (labeled GB in the plot). Qualitative reconstructions on the right compare Full VGGT against VGGT + Relay3R on the same scene.}
    \label{fig:external_acceleration}
\end{minipage}

    \par\vspace{\dbltextfloatsep}
}]
\appendix
\section{Conceptual overview and sequence-length scaling}
\label{sec:supp_overview}

\paragraph{How black-box acceleration works.}
Figure~\ref{fig:external_acceleration} (top) illustrates the core idea of Relay3R in contrast to standard full-frame reconstruction.
In full-frame inference, every video frame enters the heavy reconstruction backbone, so both runtime and GPU memory grow rapidly as the sequence gets longer.
Relay3R avoids modifying model weights, attention layers, or internal tokens.
Instead, it feeds only a sparse set of representative anchor frames (keyframes) into the frozen backbone in one pass, and then uses optical flow, camera pose estimation (PnP), and reliability-aware depth propagation outside the model to recover cameras and dense 3D geometry for all remaining frames.
Because Relay3R reads only standard public outputs (cameras and 3D geometry), the same design applies directly to backbones such as VGGT, $\pi^3$, and MapAnything, while windowed models like LoGeR are supported through the lightweight adapter described in Sec.~\ref{sec:supp_loger_adapter}.

\paragraph{Controlled long-sequence acceleration study.}
To show directly how acceleration behaves as sequences grow longer, the bottom panels of Fig.~\ref{fig:external_acceleration} evaluate nested 100-, 200-, 500-, and 1,000-frame prefixes from the same ScanNet sequence (\texttt{scene0711\_00}, $518\times 392$) on a single RTX PRO 6000 Blackwell GPU.
Using nested prefixes of one scene on identical hardware removes variation from scene content and GPU differences, isolating the effect of input length alone.
Table~\ref{tab:supp_length_scaling} reports the exact timing, throughput, speedup, and peak GPU memory measurements behind these curves, where Relay3R uses its standard anchor budgets ($K = 38, 69, 176, 348$, roughly 35\% of input frames).

As sequence length increases from 100 to 1,000 frames, Full VGGT's runtime jumps by more than $61\times$ (from 5.21\,s to 322.26\,s, dropping from 19.19 to 3.10\,FPS) and its peak GPU memory climbs from 11.34 to 71.07\,GiB, driven by quadratic global attention across all input frames.
With Relay3R, the backbone processes only about one third as many frames, while optical flow and geometric recovery scale linearly with the remaining frames.
As a result, Relay3R's advantage grows substantially on longer sequences: speedup rises from $2.48\times$ at 100 frames to $3.54\times$ at 200 frames, $5.08\times$ at 500 frames, and $5.51\times$ at 1,000 frames (maintaining 17.11\,FPS instead of 3.10\,FPS), while peak memory savings increase from 25.1\% to 53.1\% (cutting 1,000-frame usage from 71.07 to 33.36\,GiB).
On shorter clips, fixed overhead from optical flow and geometric recovery limits the gain; on longer sequences, quadratic backbone cost dominates, so skipping two thirds of the frames yields much larger savings.
This controlled single-scene prefix test isolates runtime and memory scaling; multi-dataset accuracy and efficiency comparisons appear in the sections below.

\begin{table}[!t]
    \centering
    \caption{Controlled sequence-length scaling on nested prefixes of ScanNet \texttt{scene0711\_00} ($518\times 392$, RTX PRO 6000 Blackwell). Times are three-run means including input transfer and CPU pose conversion; memory is peak GPU allocation in GiB.}
    \label{tab:supp_length_scaling}
    \footnotesize
    \begin{relaytabular}{\linewidth}{7}{rrccccc}
        \toprule
        $N$ & $K$ & Method & Time (s)$\downarrow$ & FPS$\uparrow$ & Speedup$\uparrow$ & Mem. (GiB)$\downarrow$ \\
        \midrule
        100 & 100 & Full VGGT & 5.21 & 19.19 & $1.00\times$ & 11.34 \\
        \rowcolor{relayblue}
        100 & 38 & + Relay3R & \textbf{2.10} & \textbf{47.51} & \textbf{2.48$\times$} & \textbf{8.49} ($-25.1\%$) \\
        \cmidrule(lr){1-7}
        200 & 200 & Full VGGT & 16.32 & 12.25 & $1.00\times$ & 17.97 \\
        \rowcolor{relayblue}
        200 & 69 & + Relay3R & \textbf{4.61} & \textbf{43.35} & \textbf{3.54$\times$} & \textbf{10.61} ($-41.0\%$) \\
        \cmidrule(lr){1-7}
        500 & 500 & Full VGGT & 85.86 & 5.82 & $1.00\times$ & 37.89 \\
        \rowcolor{relayblue}
        500 & 176 & + Relay3R & \textbf{16.91} & \textbf{29.56} & \textbf{5.08$\times$} & \textbf{19.08} ($-49.6\%$) \\
        \cmidrule(lr){1-7}
        1000 & 1000 & Full VGGT & 322.26 & 3.10 & $1.00\times$ & 71.07 \\
        \rowcolor{relayblue}
        1000 & 348 & + Relay3R & \textbf{58.44} & \textbf{17.11} & \textbf{5.51$\times$} & \textbf{33.36} ($-53.1\%$) \\
        \bottomrule
    \end{relaytabular}
\end{table}

\section{Complete algorithmic and mathematical details}
\label{sec:supp_method_details}

This section provides the exact algorithms and mathematical rules behind Relay3R so that every step is reproducible.
Algorithm~\ref{alg:relay3r_overview} summarizes the end-to-end black-box pipeline introduced in the main paper: selecting anchor frames (Algorithm~\ref{alg:anchor_selection}), running one frozen backbone pass on the anchors, and recovering camera poses (Algorithm~\ref{alg:camera_recovery}) and dense geometry (Algorithm~\ref{alg:geometry_recovery}) for all remaining frames.
The numerical settings below correspond to VGGT; other reconstruction backbones use the same pipeline structure with their own model-specific input formats and budgets.

\begin{algorithm}[!t]
\caption{End-to-End Relay3R Inference (Black-Box Mode)}
\label{alg:relay3r_overview}
\footnotesize
\begin{algorithmic}[1]
\raggedright
\Require Ordered RGB sequence $\mathcal{I} = \{I_i\}_{i=1}^{N}$; frozen backbone $\mathcal{F}$; frozen optical-flow model $\mathcal{M}_{\mathrm{flow}}$; anchor budget $K \in [2, N]$; optional chunk size $B$.
\Ensure Per-frame camera poses $\{\widehat{\mathbf{T}}_i\}_{i=1}^{N}$, intrinsics $\{\mathbf{K}_i\}_{i=1}^{N}$, dense depths $\{\widehat{z}_i\}_{i=1}^{N}$, confidences $\{c_i\}_{i=1}^{N}$, and 3D points.
\State Select $K$ ordered anchor indices $\mathcal{A} \leftarrow \textsc{SelectAnchors}(\mathcal{I}, K)$ \Comment{Alg.~\ref{alg:anchor_selection}}
\State Run one black-box backbone pass on anchor frames only:
\State \quad $\{\mathbf{T}_a, \mathbf{K}_a, \mathbf{G}_a, c_a\}_{a \in \mathcal{A}} \leftarrow \mathcal{F}(\{I_a\}_{a \in \mathcal{A}})$
\State Convert anchor predictions to a common camera-to-world frame and depth scale; keep all anchor outputs fixed
\State Partition remaining frames $\mathcal{R} = \{1,\dots,N\} \setminus \mathcal{A}$ into chunks of size $B$ \Comment{bounds working memory}
\For{each chunk $\mathcal{B} \subseteq \mathcal{R}$}
    \For{each non-anchor frame $t \in \mathcal{B}$}
        \State Find nearest bracketing anchors $l < t < r$ in $\mathcal{A}$
        \State Set temporal weights $\lambda_l \leftarrow (r-t)/(r-l)$, $\lambda_r \leftarrow 1-\lambda_l$
        \State Estimate target-to-anchor flows $\mathbf{f}_{t \rightarrow l} \leftarrow \mathcal{M}_{\mathrm{flow}}(I_t, I_l)$ and $\mathbf{f}_{t \rightarrow r} \leftarrow \mathcal{M}_{\mathrm{flow}}(I_t, I_r)$; denote $\mathbf{f}_t = (\mathbf{f}_{t \rightarrow l}, \mathbf{f}_{t \rightarrow r})$
        \State $(\widehat{\mathbf{T}}_t, \mathbf{K}_t, Q_t) \leftarrow \textsc{RecoverCamera}(t, l, r, \mathbf{f}_t, \lambda_l, \lambda_r)$ \Comment{Alg.~\ref{alg:camera_recovery}}
        \State $(\widehat{z}_t, c_t, \widehat{\mathbf{x}}_t) \leftarrow \textsc{RecoverGeometry}(t, l, r, \widehat{\mathbf{T}}_t, \mathbf{K}_t, Q_t, \mathbf{f}_t)$ \Comment{Alg.~\ref{alg:geometry_recovery}}
    \EndFor
\EndFor
\State Assemble anchor outputs ($a \in \mathcal{A}$) and recovered outputs ($t \in \mathcal{R}$) in sequence order
\State \Return $\{\widehat{\mathbf{T}}_i, \mathbf{K}_i, \widehat{z}_i, c_i, \widehat{\mathbf{x}}_i\}_{i=1}^{N}$
\end{algorithmic}
\end{algorithm}

\begin{algorithm}[!t]
\caption{Motion-Balanced Anchor Selection}
\label{alg:anchor_selection}
\footnotesize
\begin{algorithmic}[1]
\raggedright
\Require Ordered RGB sequence $\mathcal{I} = \{I_i\}_{i=1}^{N}$; anchor budget $K \in [2, N]$.
\Ensure Ordered anchor index set $\mathcal{A} = \{i_0, \dots, i_{K-1}\}$ with $i_0 = 1$ and $i_{K-1} = N$.
\If{$K = N$}
    \State \Return $\{1, 2, \dots, N\}$
\EndIf
\For{$i = 1$ to $N$}
    \State Convert $I_i$ to $64\times 48$ grayscale $I_i^{\mathrm{g}}$
    \State Standardize brightness: $\bar{I}_i \leftarrow (I_i^{\mathrm{g}} - \mu(I_i^{\mathrm{g}})) / (\sigma(I_i^{\mathrm{g}}) + 10^{-6})$
\EndFor
\For{$i = 2$ to $N$}
    \State $D_{\mathrm{img}} \leftarrow \operatorname{mean}(|\bar{I}_i - \bar{I}_{i-1}|)$ \Comment{whole-image change}
    \State Partition $|\bar{I}_i - \bar{I}_{i-1}|$ into a $4\times 4$ grid and compute 16 cell means
    \State $D_{\mathrm{grid}} \leftarrow \text{lower median of the 16 cell means}$
    \State $m_i \leftarrow \tfrac{1}{2}(D_{\mathrm{img}} + D_{\mathrm{grid}})$
\EndFor
\State Compute evenly spaced indices $u_s$ for $s = 0, \dots, K-1$ (with $u_0 = 1$, $u_{K-1} = N$)
\State Compute total change $S_N \leftarrow \sum_{j=2}^{N} m_j$
\If{$S_N$ is negligible}
    \State \Return $\{u_0, u_1, \dots, u_{K-1}\}$ \Comment{uniform fallback}
\EndIf
\State Set cumulative motion $M_i \leftarrow (\sum_{j=2}^{i} m_j)/S_N$ for $i = 1, \dots, N$ ($M_1 = 0$)
\For{$s = 0$ to $K-1$}
    \State $q_s \leftarrow \min\{i \in [1, N] : M_i \ge s/(K-1)\}$
    \State $h_s \leftarrow \operatorname{clip}\bigl((u_s + q_s)/2,\, u_s - 2,\, u_s + 2\bigr)$ \Comment{target index}
\EndFor
\State Set minimum gap $g_{\min} \leftarrow 2$ (reduced to $1$ if $K$ prevents spacing 2)
\State Using dynamic programming, choose $i_0, \dots, i_{K-1}$ maximizing
\State \quad $\sum_{s=0}^{K-1}\bigl(-|i_s - h_s| - 10^{-3}|i_s - u_s|\bigr)$
\State \quad subject to $i_0 = 1$, $i_{K-1} = N$, $|i_s - u_s| \le 2$, and $i_s - i_{s-1} \ge g_{\min}$
\State \Return $\mathcal{A} = \{i_0, i_1, \dots, i_{K-1}\}$
\end{algorithmic}
\end{algorithm}

\paragraph{Image change and anchor selection.}
The goal of anchor selection is to cover the entire sequence evenly while placing slightly more anchors where the scene changes quickly, without running any neural network first (Algorithm~\ref{alg:anchor_selection}).
We resize every frame to $64\times 48$ grayscale and standardize its brightness by subtracting its mean intensity and dividing by its standard deviation plus $10^{-6}$.
Between consecutive frames, we compute two complementary change measures: the whole-image mean absolute difference $D_{\rm img}$, and the lower median of the sixteen mean differences across a $4\times 4$ spatial grid, $D_{\rm grid}$, which prevents motion in a single small region from dominating the score.
Averaging $D_{\rm img}$ and $D_{\rm grid}$ gives the per-step change score, and normalizing its running sum through frame $i$ by the sequence total yields the cumulative motion curve $M_i \in [0, 1]$.
If total image change is negligible, we simply fall back to evenly spaced frames.

For zero-based anchor slot $s \in \{0, \dots, K-1\}$, let $u_s$ be its evenly spaced frame index and $q_s$ be the earliest frame whose cumulative motion reaches fraction $s/(K-1)$.
We place each anchor's target midway between uniform spacing and motion quantile, bounded within two frames of the uniform position:
$h_s=\operatorname{clip}((u_s+q_s)/2,u_s-2,u_s+2)$.
Dynamic programming then jointly chooses all indices $i_0, \dots, i_{K-1}$ to maximize $\sum_s \bigl(-|i_s-h_s|-10^{-3}|i_s-u_s|\bigr)$ subject to strictly increasing order, fixed start and end frames ($i_0=1$, $i_{K-1}=N$), bounded shift $|i_s - u_s| \le 2$, and a minimum spacing of two frames (relaxed to one frame when $K$ is too large for spacing two).
When $K=N$, all frames are kept.
Every anchor budget uses this same rule, with no visual-similarity thresholds or learned scoring modules.

For VGGT, the anchor counts are $K=38, 69, 176, 348$ for sequences of $N=100, 200, 500, 1000$ frames, respectively.
These budgets are fixed in advance from the sequence length rather than rounded from a fixed percentage.
Under the 1,000-frame limit, shorter sequences keep their true length and matching budget (for example, \texttt{stairs/seq-01} and \texttt{stairs/seq-04} have 500 frames and use $K=176$, while the 108- and 192-frame ScanNet clips use 39 and 68 anchors).

\begin{algorithm}[!t]
\caption{Dual-Anchor Camera Recovery}
\label{alg:camera_recovery}
\footnotesize
\begin{algorithmic}[1]
\raggedright
\Require Non-anchor frame $t$; bracketing anchors $a \in \{l, r\}$ with $(\mathbf{T}_a, \mathbf{K}_a, \mathbf{G}_a, c_a)$; optical flows $\mathbf{f}_{t \rightarrow a}$; temporal weights $(\lambda_l, \lambda_r)$.
\Ensure Camera-to-world pose $\widehat{\mathbf{T}}_t$, intrinsics $\mathbf{K}_t$, and camera fit score $Q_t$.
\State Interpolate intrinsics $\mathbf{K}_t \leftarrow \lambda_l \mathbf{K}_l + \lambda_r \mathbf{K}_r$
\State Build fallback pose $\mathbf{T}_t^{\mathrm{init}}$ by blending anchor translations linearly and projecting the weighted rotation blend onto $\mathrm{SO}(3)$ via SVD
\State Build raw candidate pool: sample $\approx 256$ regular grid pixels $\mathbf{p}$ per anchor (up to 512 raw candidates before filtering)
\For{each candidate pixel $\mathbf{p}$ and anchor $a \in \{l, r\}$}
    \State Map $\mathbf{q}_a(\mathbf{p}) \leftarrow \mathbf{p} + \mathbf{f}_{t \rightarrow a}(\mathbf{p})$
    \State Look up world 3D point $\mathbf{X}_w^a(\mathbf{p}) \leftarrow \mathbf{T}_a \Pi^{-1}(\mathbf{q}_a(\mathbf{p}), \mathbf{G}_a, \mathbf{K}_a)$
    \State Keep match only if $\mathbf{q}_a$ is in-bounds, values are finite, depth $z_a > 0$, and confidence is valid
\EndFor
\For{each valid candidate match $j$}
    \If{both anchors $l, r$ are valid at $\mathbf{p}_j$}
        \State Compute agreement $a_j$ from Eq.~\eqref{eq:supp_dual_agreement} \Comment{higher when anchors agree}
    \Else
        \State Keep single-sided match with lower selection priority
    \EndIf
\EndFor
\State Partition the image into an $8\times 8$ grid and sort valid matches inside each cell by $a_j$
\State Sub-select final PnP set $\mathcal{M}$ (at most 128 matches from the filtered pool) by visiting non-empty cells in round-robin order
\If{$|\mathcal{M}| < 24$}
    \State \Return $(\mathbf{T}_t^{\mathrm{init}}, \mathbf{K}_t, 0.25)$ \Comment{fallback to interpolated pose}
\EndIf
\State Estimate initial world-to-camera pose $\mathbf{T}_{\mathrm{w2c}}^{(0)}$ jointly from $\mathcal{M}$ via EPnP with 64 random-consensus trials (4\,px threshold, 0.99 confidence)
\If{estimation fails or accepted match count $< 24$}
    \State \Return $(\mathbf{T}_t^{\mathrm{init}}, \mathbf{K}_t, 0.25)$
\EndIf
\State Compute initial pixel errors $r_j$ on accepted matches and scale $s_\rho \leftarrow \max(1.4826\,\operatorname{MAD}(r), \epsilon_{\mathrm{fp64}})$
\State Set dual-anchor weights $w_j \leftarrow 0.5 + 0.5 a_j$ (or $w_j \leftarrow 1$ if single-sided)
\State Refine $\mathbf{T}_{\mathrm{w2c}}$ for 3 iterations by robust weighted least squares, down-weighting large errors with scale constant $2.3849$ and weights $w_j$
\If{refinement fails or median pixel error $e_{\mathrm{med}} > 8$\,px}
    \State Fall back to the best valid pose among standard refinement, initial EPnP, or $\mathbf{T}_t^{\mathrm{init}}$
\EndIf
\State Invert $\mathbf{T}_{\mathrm{w2c}}$ to camera-to-world pose $\widehat{\mathbf{T}}_t$
\State Compute $Q_t \leftarrow \operatorname{clip}\bigl(0.5 + 0.5\,r_{\mathrm{in}}\exp(-e_{\mathrm{med}}/4),\, 0.25,\, 1\bigr)$ ($0.25$ on fallback)
\State \Return $(\widehat{\mathbf{T}}_t, \mathbf{K}_t, Q_t)$
\end{algorithmic}
\end{algorithm}

\paragraph{Checking image matches before estimating the camera.}
To recover a non-anchor frame's camera pose accurately without letting one textured corner dominate the solve, we match pixels to both bracketing anchors and balance the matches across the image (Algorithm~\ref{alg:camera_recovery}).
Matching proceeds in two stages: (i)~candidate pool generation samples roughly 256 regularly spaced target pixels per bracketing anchor (up to 512 raw 2D--3D candidates before validity filtering), and (ii)~spatially balanced sub-selection retains at most 128 filtered matches spread across an $8\times 8$ image grid via round-robin selection for the PnP solve (matching the 128-match PnP budget in the main paper).
Matches from both anchors are pooled into one joint camera solve using EPnP with 64 random-consensus trials, a 4-pixel acceptance threshold, and 0.99 confidence to reject outliers.
When both anchors provide valid 3D world locations for the same target pixel, we score their 3D agreement as
\begin{equation}
    \begin{gathered}
        s_j=\tfrac12\max(|z_l|+|z_r|,10^{-4}),\\
        a_j=\exp\!\left[-\frac{\|\mathbf X_w^l-\mathbf X_w^r\|_2}
        {0.05s_j+10^{-6}}\right].
    \end{gathered}
    \label{eq:supp_dual_agreement}
\end{equation}
Here $a_j \in (0, 1]$ approaches $1$ when the two anchors agree closely and drops smoothly toward $0$ when they conflict.
We rank candidates by $a_j$ during grid selection and weight accepted matches during refinement by $w_j=0.5+0.5a_j$ (or $w_j=1$ when only one anchor is valid at that pixel), so conflicting matches are down-weighted rather than abruptly discarded.
We refine the world-to-camera pose for three iterations and then invert it to obtain the camera-to-world pose $\widehat{\mathbf T}_t$.
Initial reprojection errors set the adaptive error scale
$s_{\rho}=\max(1.4826\,\operatorname{MAD}(r),\epsilon_{\rm fp64})$,
where $\operatorname{MAD}(r)$ is the median absolute deviation from the median error and $\epsilon_{\rm fp64}$ prevents division by zero.
Large residual errors are smoothly down-weighted using the robust scale constant $2.3849$.
If too few matches pass filtering or refinement yields a median error above 8 pixels, Relay3R safely falls back to the best earlier valid pose or the interpolated anchor pose.

\begin{algorithm}[!t]
\caption{Reliability-Aware Dense Geometry Recovery}
\label{alg:geometry_recovery}
\footnotesize
\begin{algorithmic}[1]
\raggedright
\Require Target image $I_t$, camera $(\widehat{\mathbf{T}}_t, \mathbf{K}_t)$, fit score $Q_t$; anchors $a \in \{l, r\}$ with $(I_a, \mathbf{T}_a, \mathbf{G}_a, c_a)$; flows $\mathbf{f}_{t \rightarrow a}$; weights $(\lambda_l, \lambda_r)$.
\Ensure Full-resolution depth $\widehat{z}_t$, confidence $c_t$, and local 3D points $\widehat{\mathbf{x}}_t$.
\State \textbf{Step 1: Rigid transport and validity checks.}
\For{each anchor $a \in \{l, r\}$ and pixel $\mathbf{p}$}
    \State Map $\mathbf{q}_a \leftarrow \mathbf{p} + \mathbf{f}_{t \rightarrow a}(\mathbf{p})$; bilinearly sample anchor 3D point $\mathbf{x}_a(\mathbf{q}_a)$
    \State Record sampled anchor depth $z_a^{\mathrm{F}} \leftarrow [\mathbf{x}_a(\mathbf{q}_a)]_z$
    \State Transform to target frame: $\widetilde{\mathbf{x}}_t^a \leftarrow [\widehat{\mathbf{T}}_t^{-1}\mathbf{T}_a \bar{\mathbf{x}}_a(\mathbf{q}_a)]_{1:3}$
    \State Place onto target viewing ray: $\mathbf{g}_t^a \leftarrow [\widetilde{\mathbf{x}}_t^a]_z\,\mathbf{r}_t(\mathbf{p})$
    \State Evaluate match validity $V_a^{\mathrm{F}}$ and reprojection validity $V_a^{\mathrm{R}}$ (reprojected point $\mathbf{u}_a$ inside anchor $a$ with positive depth)
\EndFor
\State \textbf{Step 2: Boundary-aware fusion on coarse grid.}
\State Compute anchor boundary score $E_a$, pixel mismatch $d_a^{\mathrm{pix}} = \|\mathbf{q}_a - \mathbf{u}_a\|_2$, reliability weights $\omega_a = \lambda_a c_a^{\mathrm{R}}$ (Eq.~\eqref{eq:supp_rigid_weights}), and disagreement $d_{\mathrm{R}}$ (Eq.~\eqref{eq:supp_rigid_disagreement})
\If{both $\omega_l, \omega_r > 0$ and $d_{\mathrm{R}} > 0.05$}
    \State Keep single-surface estimate $\mathbf{g}_t^{a^\star}$ with larger $\omega_a$ (left on ties)
\ElsIf{$\omega_l + \omega_r > 0$}
    \State Combine smoothly: $\mathbf{g}_t^{\mathrm{R}} \leftarrow (\omega_l \mathbf{g}_t^l + \omega_r \mathbf{g}_t^r) / (\omega_l + \omega_r)$
\Else
    \State Mark depth and confidence as missing (zero)
\EndIf
\State Compute fused confidence using Eq.~\eqref{eq:supp_conf_sampling}
\State \textbf{Step 3: Boundary-aware upsampling and hole filling.}
\State Upsample to full resolution by confidence-weighted averaging; switch to the nearest coarse sample where the local $3\times 3$ valid depth range exceeds $\max(0.05\bar{z}, 0.05)$
\For{each pixel with both depth and confidence equal to zero}
    \State Search its $7\times 7$ neighbourhood for positive-confidence samples with depth $> 10^{-6}$
    \State Pick donor maximizing $\text{conf.}\times\exp[-\frac{1}{2}(e_{\mathrm{RGB,rms}}/0.12)^2]$
    \State Average neighbours within depth $\max(0.05 z_{\mathrm{donor}}, 0.03)$ using the same weights; scale filled confidence by $0.25$ (single pass)
\EndFor
\State Denote the resulting full-resolution depth map by $z^{\mathrm{R}}$
\State \textbf{Step 4: Flow-guided log-space correction.}
\State Compute $z^{\mathrm{F}} \leftarrow \lambda_l z_l^{\mathrm{F}} + \lambda_r z_r^{\mathrm{F}}$, colour errors $e_a = \|I_t(\mathbf{p}) - I_a(\mathbf{q}_a)\|_2$, and discrepancies $(d, b)$ (Eq.~\eqref{eq:supp_flow_discrepancy})
\State Evaluate gates $G_{\mathrm{high}}, G_{\mathrm{mid}}$ (Eq.~\eqref{eq:supp_flow_gates}) and blend weight $\alpha_t$ (Eq.~\eqref{eq:supp_flow_blend})
\State $z_t \leftarrow \exp\bigl[(1-\alpha_t)\log z^{\mathrm{R}} + \alpha_t \log z^{\mathrm{F}}\bigr]$ \Comment{unchanged where $\alpha_t = 0$}
\State \textbf{Step 5: Bounded log-depth refinement.}
\State Compute $\bar{\ell}$, $\Delta$ (Eq.~\eqref{eq:supp_log_median}), and update gate $g_t$ (Eq.~\eqref{eq:supp_log_gate})
\State $\widehat{z}_t \leftarrow z_t \exp\bigl[g_t \operatorname{clip}(\Delta,\, -\log 1.15,\, \log 1.15)\bigr]$
\State Unproject final local 3D points: $\widehat{\mathbf{x}}_t \leftarrow \widehat{z}_t\,\mathbf{r}_t(\mathbf{p})$
\State \Return $(\widehat{z}_t, c_t, \widehat{\mathbf{x}}_t)$
\end{algorithmic}
\end{algorithm}

\paragraph{Depth estimates and validity checks.}
Once the target camera pose $\widehat{\mathbf T}_t$ is fixed, we recover dense per-pixel depth by transporting 3D points from both bracketing anchors (Algorithm~\ref{alg:geometry_recovery}, Step~1).
Optical flow maps each target pixel $\mathbf p$ to location $\mathbf q_a=\mathbf p+\mathbf f_{t\rightarrow a}(\mathbf p)$ in anchor $a\in\{l,r\}$.
We bilinearly sample the anchor's local 3D point $\mathbf x_a(\mathbf q_a)$ from its four neighbouring grid points, transform it rigidly into the target camera as
$\widetilde{\mathbf x}_t^a=[\widehat{\mathbf T}_t^{-1}\mathbf T_a
\bar{\mathbf x}_a(\mathbf q_a)]_{1:3}$,
and place its depth along the target pixel's unit-$z$ viewing ray
$\mathbf r_t=\mathbf K_t^{-1}\bar{\mathbf p}/[\mathbf K_t^{-1}\bar{\mathbf p}]_z$,
yielding the rigidly transported estimate $\mathbf g_t^a=[\widetilde{\mathbf x}_t^a]_z\mathbf r_t$.
We also record the raw sampled anchor depth $z_a^{\mathrm F}=[\mathbf x_a(\mathbf q_a)]_z$.
Because $z_a^{\mathrm F}$ remains in anchor camera coordinates, it is never used on its own; it serves only as a gated local regularizer under small viewpoint changes between neighbouring frames.

A correspondence passes the basic validity test ($V_a^{\mathrm F}$) only if $\mathbf q_a$ is finite and inside $[0,W-1]\times[0,H-1]$, the sampled and transformed 3D points are finite, both source and target depths exceed $10^{-6}$, and the target projection error is finite.
The rigidly transported estimate passes its stricter validity test ($V_a^{\mathrm R}$) only if $\mathbf g_t^a$ also reprojects to a finite point $\mathbf u_a$ inside anchor $a$ with positive depth.
Optical flow is computed only in the target-to-anchor direction.

\paragraph{Combining depths from the two anchors.}
Blindly averaging left and right anchor depths blurs sharp object edges and mixes foreground with background when one anchor is occluded.
We therefore weight each anchor by its reliability on a coarse grid before deciding whether to blend or pick one surface (Algorithm~\ref{alg:geometry_recovery}, Step~2).
Let $C_a(\mathbf q_a)$ be the backbone confidence (set to $1$ if the backbone does not output confidence).
To detect depth boundaries, $E_a$ sums the absolute horizontal and vertical forward depth differences in anchor $a$, normalized by $\max(|z_a^{\mathrm F}|,10^{-4})$.
To check geometric consistency, $d_a^{\mathrm{pix}}=\|\mathbf q_a-\mathbf u_a\|_2$ measures the pixel gap between the optical-flow match $\mathbf q_a$ and the camera-reprojected location $\mathbf u_a$.
Using temporal proximity weights $\lambda_l=(r-t)/(r-l)$ and $\lambda_r=1-\lambda_l$, we form per-anchor weights:
\begin{equation}
    \begin{gathered}
        c_a^{\mathrm R}=C_a(\mathbf q_a)V_a^{\mathrm R}Q_t
        \exp(-4E_a)\exp[-\max(d_a^{\mathrm{pix}}-2,0)],\\
        \omega_a=\lambda_a c_a^{\mathrm R}.
    \end{gathered}
    \label{eq:supp_rigid_weights}
\end{equation}
Here $Q_t=\operatorname{clip}(0.5+0.5r_{\rm in}
\exp(-e_{\rm med}/4),0.25,1)$ summarizes the camera solve quality from its accepted-match fraction $r_{\rm in}$ and median pixel error $e_{\rm med}$, defaulting to $Q_t=0.25$ on fallback poses.
Invalid estimates or non-finite confidences receive zero weight.
We measure how much the two rigidly transported points disagree via
\begin{equation}
    d_{\rm R}=\frac{\|\mathbf g_t^l-\mathbf g_t^r\|_2}
    {\max\!\left(\tfrac12(|[\mathbf g_t^l]_z|+
    |[\mathbf g_t^r]_z|),10^{-4}\right)}.
    \label{eq:supp_rigid_disagreement}
\end{equation}
Reliability falls near depth discontinuities and wherever flow and camera geometry disagree.
If both anchors have positive weight and disagree noticeably ($d_{\rm R}>0.05$), they likely observe different surfaces, so we keep only the estimate with larger $\omega_a$ (choosing the left anchor on ties).
Otherwise, when $\omega_l + \omega_r > 0$, we take the weighted average $\sum_a\omega_a\mathbf g_t^a/\sum_a\omega_a$ using the exact weight sum (even when it is below $10^{-6}$).
If only one anchor has positive weight, we keep it unchanged; if neither does, the pixel remains missing.

The combined estimate's confidence is
$A\min(C_{\rm prop},\min(\omega_l+\omega_r,1))$, where
$A=\exp(-d_{\rm R}/0.05)$ when both anchors contribute, $1$ when only one contributes, and $0$ otherwise.
Here $C_{\rm prop}$ is the clipped time-weighted mean of $C_a(\mathbf h_a)V_a^{\mathrm R}Q_t\exp(-4E_a)$, sampled at the blended anchor coordinate
\begin{equation}
    \begin{gathered}
        \mathbf h_a=\mathbf u_a+\beta_a\operatorname{clip}_{64}
        (\mathbf q_a-\mathbf u_a),\\
        \beta_a=0.15+0.85\sigma(d_a^{\mathrm{pix}}-2).
    \end{gathered}
    \label{eq:supp_conf_sampling}
\end{equation}
Here $\operatorname{clip}_{64}$ caps vector length at 64 pixels and $\sigma(x)=1/(1+\exp(-x))$ is the sigmoid function.
The coordinate $\mathbf h_a$ only queries confidence; it never alters the rigid 3D geometry.

\paragraph{Restoring image resolution and filling missing depths.}
When enlarging the coarse depth map back to full image resolution (Algorithm~\ref{alg:geometry_recovery}, Step~3), standard interpolation can again blend foreground and background edges.
We normally average nearby coarse samples weighted by their confidence, dividing by the total confidence where positive.
However, if the nearest coarse sample has positive confidence and the valid depth spread across its $3\times 3$ neighbourhood exceeds $\max(0.05\bar z,0.05)$ (where $\bar z$ is the midpoint between local minimum and maximum depths), we copy that nearest sample directly instead of blending across the edge.

After upsampling, pixels where both depth and confidence are still exactly zero are filled in a single pass from a $7\times 7$ neighbourhood containing positive-confidence samples with depth above $10^{-6}$.
We select the best donor pixel maximizing $\text{confidence} \times \exp[-\tfrac12(e_{\rm RGB,rms}/0.12)^2]$, where $e_{\rm RGB,rms}$ is the root-mean-square RGB colour difference to the missing pixel, and average all valid neighbours whose depth lies within $\max(0.05z_{\rm donor},0.03)$ of the donor using the same colour-weighted scores.
Filled pixels receive $0.25\times$ the weighted donor confidence and are not reused to fill further pixels; pixels with no suitable neighbour remain missing.
We denote the resulting full-resolution rigid depth estimate by $z^{\mathrm R}$.

\paragraph{Flow-guided depth correction.}
Occasionally, local transport errors or small dynamic motion cause $z^{\mathrm R}$ to deviate significantly even when the two bracketing anchors agree tightly along optical flow.
At full resolution (Algorithm~\ref{alg:geometry_recovery}, Step~4), we form the time-weighted anchor depth cue $z^{\mathrm F}=\lambda_l z_l^{\mathrm F} +\lambda_r z_r^{\mathrm F}$ and colour matching errors $e_a=\|I_t(\mathbf p)-I_a(\mathbf q_a)\|_2$ for RGB values in $[0,1]$.
For finite positive depths, we compute the relative difference $d$ between rigid and anchor-sampled depth, and the relative difference $b$ between the two anchors themselves:
\begin{equation}
    \begin{gathered}
        d=\frac{|z^{\mathrm R}-z^{\mathrm F}|}
        {\max(\min(|z^{\mathrm R}|,|z^{\mathrm F}|),10^{-6})},\\
        b=\frac{|z_l^{\mathrm F}-z_r^{\mathrm F}|}
        {\max(\tfrac12(|z_l^{\mathrm F}|+|z_r^{\mathrm F}|),10^{-6})}.
    \end{gathered}
    \label{eq:supp_flow_discrepancy}
\end{equation}
Let $V=V_l^{\mathrm F}\land V_r^{\mathrm F}$ also require finite $z^{\mathrm R},z^{\mathrm F}>10^{-6}$.
Depth is adjusted only when the anchors agree closely and colour consistency holds under either a strong-discrepancy gate ($G_{\rm high}$) or a moderate-discrepancy gate ($G_{\rm mid}$):
\begin{equation}
    \begin{aligned}
        G_{\rm high}={}&V\land(d>0.50)\land(b<0.30)\\
        &\land\bigl(\min(e_l,e_r)<0.20\bigr),\\
        G_{\rm mid}={}&V\land(0.10\leq d\leq0.50)\land(b<0.15)\\
        &\land(e_l<0.20)\land(e_r<0.20).
    \end{aligned}
    \label{eq:supp_flow_gates}
\end{equation}
These gates set the log-space blending weight $\alpha_t$ and update the depth smoothly:
\begin{equation}
    \begin{gathered}
        \alpha_t=\begin{cases}
            \sigma((d-0.50)/0.10), & G_{\rm high},\\
            0.50\sigma((d-0.20)/0.08), & G_{\rm mid},\\
            0, & \text{otherwise},
        \end{cases}\\
        z_t=\exp\!\left[(1-\alpha_t)\log z^{\mathrm R}
            +\alpha_t\log z^{\mathrm F}\right].
    \end{gathered}
    \label{eq:supp_flow_blend}
\end{equation}
Pixels failing both gates keep $z^{\mathrm R}$ unchanged, and the recovered camera pose is never modified.

\begin{figure*}[!t]
    \centering
    \includegraphics[width=\textwidth,pagebox=cropbox]{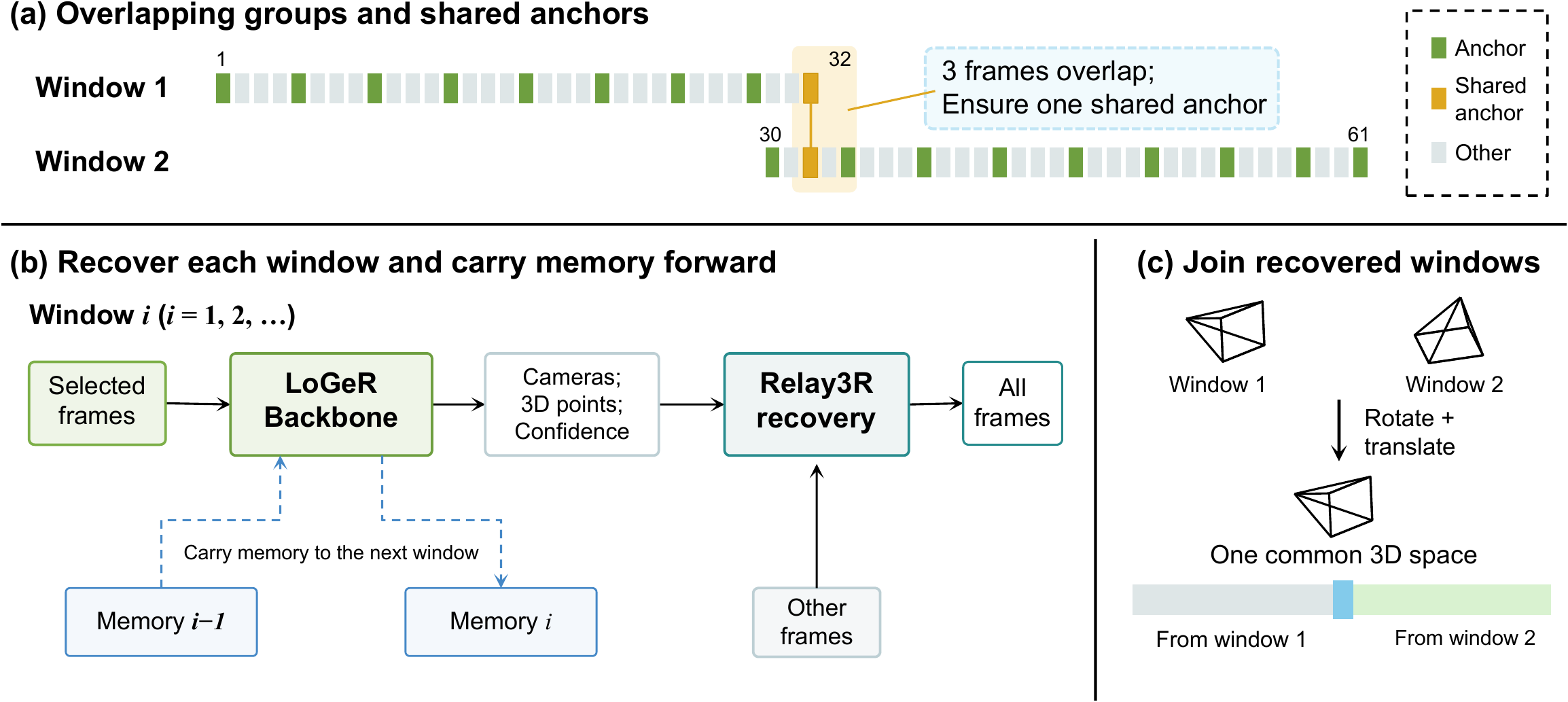}
    \caption{\textbf{LoGeR integration with Relay3R.}
    (a) Adjacent windows contain up to 32 frames and overlap by three frames; up to nine anchors are selected initially, and a shared anchor is added in the overlap where needed without removing the original selections.
    (b) Only selected frames enter the frozen LoGeR backbone, which carries its internal memory forward across windows and predicts anchor cameras, 3D points and confidence for Relay3R recovery of all frames.
    (c) Recovered windows are rotated and translated into one common 3D space using the first overlap frame's camera, retaining the later window's predictions on shared frames. Anchor positions in (a) are illustrative.}
    \label{fig:supp_loger_adapter}
\end{figure*}

\paragraph{Final bounded depth correction.}
Finally, to suppress mild per-frame depth jitter without distorting well-supported geometry (Algorithm~\ref{alg:geometry_recovery}, Step~5), we apply a bounded median update in log-depth space, where relative errors are symmetric at near and far ranges.
Let $\ell_t=\log z_t$ and $\ell_a=\log z_a^{\mathrm F}$ (still in anchor camera $a$'s frame).
Using temporal weights $\lambda_l,\lambda_r$, we define
\begin{equation}
    \bar\ell=\frac{\lambda_l\ell_l+\lambda_r\ell_r}{\lambda_l+\lambda_r},
    \quad \Delta=\operatorname{median}(\ell_t,\ell_l,\ell_r)-\ell_t.
    \label{eq:supp_log_median}
\end{equation}
Let $V$ require both image matches to be valid, all depths/confidences/colour errors to be finite, and all depths to exceed $10^{-6}$.
For target confidence $c_t$, the update triggers only when colour, anchor consistency, and deviation checks all pass:
\begin{equation}
    \begin{aligned}
        g_t={}&V\land(e_l<0.20)\land(e_r<0.20)\\
        &\land(|\ell_l-\ell_r|<\log1.10)\\
        &\land\bigl[c_t<0.35\ \lor\ |\ell_t-\bar\ell|>\log1.005\bigr]\\
        &\land(|\Delta|\geq\log1.0025).
    \end{aligned}
    \label{eq:supp_log_gate}
\end{equation}
Where $g_t$ holds, depth is updated using $\eta_t=1$ and bound $\tau=\log 1.15$, capping any relative change to at most 15\%; all other pixels stay unchanged.
Local 3D points are then obtained by unprojecting along target rays as $\widehat{\mathbf x}_t = \widehat z_t\mathbf r_t$.
Note that bounding the update does not convert anchor-camera depths into target-camera coordinates, so large viewpoint changes can still make sampled anchor depths less reliable.

\section{Windowed LoGeR integration}
\label{sec:supp_loger_adapter}

\begin{algorithm}[!t]
\caption{Windowed LoGeR Integration with Relay3R}
\label{alg:loger_integration}
\footnotesize
\begin{algorithmic}[1]
\raggedright
\Require Ordered RGB sequence $\mathcal{I} = \{I_i\}_{i=1}^{N}$; frozen windowed LoGeR model $\mathcal{F}_{\mathrm{LoGeR}}$; frozen flow model $\mathcal{M}_{\mathrm{flow}}$; window length $W_{\max}=32$; overlap $O=3$; per-window anchor cap $K_w=9$.
\Ensure Full-sequence camera poses $\{\widehat{\mathbf{T}}_i\}_{i=1}^{N}$, depths $\{\widehat{z}_i\}_{i=1}^{N}$, and 3D points in one common frame.
\State Partition $\{1, \dots, N\}$ into overlapping windows $\mathcal{W}_1, \dots, \mathcal{W}_M$ of up to $W_{\max}$ frames, sharing $O$ consecutive frames between adjacent windows
\State Reset LoGeR's internal recurrent memory state $\mathbf{h}_0$ for the new sequence
\For{$m = 1$ to $M$}
    \State Select up to $K_w$ anchors $\mathcal{A}_m \subset \mathcal{W}_m$ using Alg.~\ref{alg:anchor_selection}
    \If{$m > 1$ and $\mathcal{A}_m \cap \mathcal{W}_{m-1} = \emptyset$}
        \State Add one shared anchor from the overlap $\mathcal{W}_m \cap \mathcal{W}_{m-1}$ to $\mathcal{A}_m$ without removing existing anchors
    \EndIf
    \State Run frozen LoGeR on $\{I_a\}_{a \in \mathcal{A}_m}$ with memory $\mathbf{h}_{m-1}$ to get anchor predictions $\{\mathbf{T}_a^{(m)}, \mathbf{K}_a^{(m)}, \mathbf{G}_a^{(m)}, c_a^{(m)}\}_{a \in \mathcal{A}_m}$ and updated memory $\mathbf{h}_m$
    \For{each remaining frame $t \in \mathcal{W}_m \setminus \mathcal{A}_m$}
        \State Estimate flows to bracketing anchors in $\mathcal{A}_m$ using $\mathcal{M}_{\mathrm{flow}}$
        \State Recover camera pose $\widehat{\mathbf{T}}_t^{(m)}$ and dense geometry $(\widehat{z}_t^{(m)}, c_t^{(m)}, \widehat{\mathbf{x}}_t^{(m)})$ via Algs.~\ref{alg:camera_recovery} and~\ref{alg:geometry_recovery}
    \EndFor
    \If{$m = 1$}
        \State Initialize global sequence outputs from window 1 predictions
    \Else
        \State Let $s_m$ be the first shared overlap frame in $\mathcal{W}_{m-1} \cap \mathcal{W}_m$
        \State Compute rigid alignment $\mathbf{T}_{\mathrm{align}} \leftarrow \widehat{\mathbf{T}}_{s_m}^{\mathrm{global}}\,(\widehat{\mathbf{T}}_{s_m}^{(m)})^{-1}$
        \State Rotate and translate all cameras and 3D points of window $m$ into the global coordinate frame using $\mathbf{T}_{\mathrm{align}}$
        \State Store window $m$ outputs, keeping the later window's prediction on shared overlap frames
    \EndIf
\EndFor
\State \Return $\{\widehat{\mathbf{T}}_i, \mathbf{K}_i, \widehat{z}_i, c_i, \widehat{\mathbf{x}}_i\}_{i=1}^{N}$
\end{algorithmic}
\end{algorithm}

Unlike VGGT, $\pi^3$, and MapAnything---which reconstruct all selected anchors in a single global pass---LoGeR processes a long video as a chain of overlapping frame windows while passing recurrent memory from one window to the next.
Because of this windowed memory schedule, integrating Relay3R with LoGeR requires a lightweight model-specific adapter rather than a purely black-box call (Figure~\ref{fig:supp_loger_adapter} and Algorithm~\ref{alg:loger_integration}).

In our evaluation setup, each window contains up to 32 consecutive frames, and adjacent windows share 3 overlapping frames.
Within every window, Relay3R first selects up to 9 anchors using the same motion-balanced rule (Algorithm~\ref{alg:anchor_selection}).
To keep neighbouring windows geometrically linked, the adapter checks whether the 3-frame overlap with the previous window already contains an anchor; if not, it adds one shared anchor in the overlap without removing any of the original selections.

Only these selected anchor frames enter the frozen LoGeR backbone, which predicts anchor cameras, local 3D points, and confidence maps while updating its internal recurrent memory.
This memory is reset at the start of each new video sequence and carried forward across windows by LoGeR's decoder, with all learned model weights kept strictly frozen.
Within each window, Relay3R then recovers camera poses and dense per-pixel geometry for all omitted frames using the exact same dual-anchor recovery procedures (Algorithms~\ref{alg:camera_recovery} and~\ref{alg:geometry_recovery}).

Finally, we stitch consecutive recovered windows into one shared 3D coordinate system by rigidly aligning each new window to the previous one using the camera pose of their first shared overlap frame.
All cameras and 3D points in the new window are rotated and translated by this shared rigid transform.
On overlapping frames, we keep the later window's prediction rather than averaging two copies, preventing blurred double surfaces.
Because passing internal recurrent memory requires calling LoGeR's windowed decoder directly, we categorize this setup as a model-specific integration rather than a black-box interface.

\section{Additional geometry and efficiency results}
\label{sec:supp_geometric_recovery}

\paragraph{Cost of geometric recovery components.}
To verify that Relay3R's quality safeguards add minimal compute overhead, we report runtime, throughput, and peak memory alongside the main paper's 7Scenes recovery ablation (200 frames, $K=69$, $518\times 392$ inputs).
All four variants share the exact same motion-balanced anchors and compute optical flow to both bracketing anchors.
They progressively enable each recovery component:
(1) single-anchor recovery using the 128 highest-scoring matches globally and only the nearer anchor;
(2) spreading those 128 matches evenly across the image grid;
(3) plain dual-anchor fusion, combining both anchors with simple temporal weights; and
(4) full Relay3R, adding reliability checks, boundary-aware single-surface handling, depth correction, and hole filling.

Table~\ref{tab:supp_direct_recovery_performance} reports per-sequence runtime, FPS (computed from the mean runtime per sequence), and peak allocated GPU memory on one RTX 3090.
Timing includes input transfer, backbone inference, optical flow, geometric recovery, and CPU output conversion, while excluding model loading, image decoding/preprocessing, metric scoring, and disk writes.
Moving from the simplest single-anchor baseline to full Relay3R adds less than 0.2\,s per 200-frame sequence (16.45 to 16.64\,s, about 1\%) and 0.27\,GiB of peak GPU memory.

\begin{table}[!htbp]
    \centering
    \caption{Recovery cost on 7Scenes (RTX 3090). Time: seconds per 200-frame sequence; memory: peak allocated GPU memory in GiB.}
    \label{tab:supp_direct_recovery_performance}
    \footnotesize
    \begin{relaytabular}{\linewidth}{4}{lccc}
        \toprule
        Configuration & Time$\downarrow$ & FPS$\uparrow$ & Memory$\downarrow$ \\
        \midrule
        \shortstack[l]{Single anchor +\\global sampling} & 16.51 & 12.11 & \textbf{10.31} \\
        \shortstack[l]{Single anchor +\\spatially balanced sampling} & \textbf{16.45} & \textbf{12.16} & \textbf{10.31} \\
        Plain dual-anchor fusion & 16.54 & 12.09 & \textbf{10.31} \\
        \rowcolor{relayblue}
        Relay3R & 16.64 & 12.02 & 10.58 \\
        \bottomrule
    \end{relaytabular}
\end{table}

\paragraph{Per-sequence reconstruction gains.}
Table~\ref{tab:supp_direct_recovery_paired} isolates the effect of Relay3R's reliability-aware dense geometry recovery by comparing it directly against plain dual-anchor fusion on the full 7Scenes test split while keeping camera poses identical.
Following the main paper, Accuracy (Acc.) measures the average distance from predicted points to their nearest reference points, Completion (Comp.) measures the reverse distance, Chamfer (CD) averages the two, and Normal Consistency (NC) measures agreement in surface orientation (lower distances and higher NC are better).
Relay3R improves Completion and Chamfer on 100\% of test sequences, cutting overall Completion error by 12.03\% and Chamfer error by 6.96\% at virtually unchanged runtime.

\begin{table}[!htbp]
    \centering
    \caption{Plain dual-anchor fusion $\rightarrow$ Relay3R on 7Scenes with identical cameras. Positive values favor Relay3R. Overall mean gain compares dataset averages; per-sequence gain averages the percentage change of each sequence; win rate is the percentage of sequences improved.}
    \label{tab:supp_direct_recovery_paired}
    \footnotesize
    \begin{relaytabular}{\linewidth}{4}{lccc}
        \toprule
        Metric & \shortstack{Overall mean\\gain (\%)} & \shortstack{Per-seq. gain (\%)\\{}[95\% CI]} & \shortstack{Win rate\\(\%)} \\
        \midrule
        Acc. & 1.666 & \shortstack{3.038\\{}[0.933, 5.250]} & 72.2 \\
        Comp. & 12.027 & \shortstack{14.178\\{}[12.221, 15.973]} & 100.0 \\
        CD & 6.960 & \shortstack{9.181\\{}[7.454, 10.862]} & 100.0 \\
        NC & 0.692 & \shortstack{0.691\\{}[0.437, 0.942]} & 88.9 \\
        \bottomrule
    \end{relaytabular}
\end{table}

\paragraph{Point construction versus anchor budget on NeuralRGBD.}
Because Relay3R builds 3D points by unprojecting depth with predicted cameras rather than calling VGGT's native point-map head, Table~\ref{tab:supp_output_paths_200} separates those two factors on NeuralRGBD~\cite{azinovic2022neuralrgbd} (200 frames, $518\times 392$).
The top block keeps all 200 frames in the backbone and compares VGGT's direct point-map head against standalone depth-and-camera unprojection (matching Table~\ref{tab:supp_full_neuralrgbd_vggt}): unprojection lowers Chamfer error by 6.97\%, with a small decrease in NC.
The bottom block fixes Relay3R's end-to-end depth-and-camera pipeline and reduces backbone frames from $K=200$ to $K=69$: using fewer anchors slightly improves Completion ($-2.29\%$) while increasing Accuracy and Chamfer errors by 14.47\% and 5.28\% (the 95\% interval for NC spans zero).

\begin{table}[!htbp]
    \centering
    \caption{Controlled NeuralRGBD comparisons with VGGT (200 frames, $518\times 392$). Top: point construction using all frames. Bottom: anchor budget within Relay3R's depth-and-camera pipeline. Distances are in metres; NC is unitless.}
    \label{tab:supp_output_paths_200}
    \footnotesize
    \begin{relaytabular}{\linewidth}{5}{lcccc}
        \toprule
        Output / budget & Acc.$\downarrow$ & Comp.$\downarrow$ & CD$\downarrow$ & NC$\uparrow$ \\
        \midrule
        Native point head & 0.01065 & 0.01315 & 0.01190 & \textbf{0.52169} \\
        Depth + camera & \textbf{0.00980} & \textbf{0.01234} & \textbf{0.01107} & 0.51797 \\
        \midrule
        $K=200$ & \textbf{0.01002} & 0.01218 & \textbf{0.01110} & \textbf{0.52140} \\
        \rowcolor{relayblue}
        $K=69$ & 0.01147 & \textbf{0.01191} & 0.01169 & 0.51946 \\
        \bottomrule
    \end{relaytabular}
\end{table}

\section{Additional \texorpdfstring{$\pi^3$}{pi3} reconstruction results}
\label{sec:supp_pi3_reconstruction}

To evaluate how Relay3R compares against accelerators built specifically for $\pi^3$, Table~\ref{tab:7scenes_pi3_reconstruction} compares full $\pi^3$, Speed3R~\cite{ren2026speed3r}, SAF3R~\cite{deng2026saf3r}, and $\pi^3$+Relay3R on the official 7Scenes test split under the same evaluation protocol as the main paper.
Every sequence receives equal weight, and $N$ denotes the maximum frame limit (shorter sequences keep all available frames).
FPS excludes metric evaluation, and memory is peak allocated GPU memory.

Across every tested frame limit and GPU, Relay3R achieves the lowest Chamfer error and lowest peak GPU memory.
At 500 frames on an RTX 3090 (24\,GB), it is the only method able to finish without running out of memory.
On an RTX PRO 6000 Blackwell (96\,GB), Relay3R uses roughly half the memory of Speed3R while achieving lower Chamfer error, whereas Speed3R attains higher throughput and full $\pi^3$ retains slightly lower Accuracy error.

\begin{table}[!t]
        \centering
        \caption{7Scenes reconstruction with $\pi^3$ and its accelerators.
        Bold and underlined values mark the best and second-best results
        within each GPU and frame limit. CD denotes Chamfer error;
        memory is in GiB.}
        \label{tab:7scenes_pi3_reconstruction}
        \footnotesize
        \setlength{\tabcolsep}{0.8pt}
        \renewcommand{\arraystretch}{1.0}
        \begin{relaytabular}{\linewidth}{8}{rlcccccc}
            \toprule
            \multicolumn{8}{c}{\textbf{RTX 3090 (24\,GB)}} \\
            \midrule
            $N$ & Method & Acc.$\downarrow$ & Comp.$\downarrow$ & CD$\downarrow$
            & NC$\uparrow$ & FPS$\uparrow$ & Mem.$\downarrow$ \\
            \midrule
            100 & $\pi^3$ & \underline{0.00878} & \underline{0.01307} & \underline{0.01093} & 0.5631 & 4.23 & \underline{8.52} \\
             & Speed3R & 0.01010 & 0.01340 & 0.01175 & \underline{0.5649} & \underline{11.62} & 9.52 \\
             & SAF3R & \textbf{0.00865} & 0.01323 & 0.01094 & 0.5635 & 7.59 & 8.71 \\
             \rowcolor{relayblue}
             & Relay3R & 0.00921 & \textbf{0.01203} & \textbf{0.01062} & \textbf{0.5667} & \textbf{14.96} & \textbf{6.46} \\
            \midrule
            200 & $\pi^3$ & \textbf{0.00723} & \underline{0.01101} & \underline{0.00912} & 0.5434 & 2.39 & \underline{13.46} \\
             & Speed3R & 0.00930 & 0.01162 & 0.01046 & \underline{0.5445} & \textbf{11.62} & 15.45 \\
             & SAF3R & \underline{0.00724} & 0.01114 & 0.00919 & 0.5435 & 7.28 & 14.22 \\
             \rowcolor{relayblue}
             & Relay3R & 0.00759 & \textbf{0.00991} & \textbf{0.00875} & \textbf{0.5466} & \underline{10.71} & \textbf{9.22} \\
            \midrule
            500 & $\pi^3$ & -- & -- & -- & -- & -- & OOM \\
             & Speed3R & -- & -- & -- & -- & -- & OOM \\
             & SAF3R & -- & -- & -- & -- & -- & OOM \\
             \rowcolor{relayblue}
             & Relay3R & \textbf{0.01125} & \textbf{0.01427} & \textbf{0.01276} & \textbf{0.5244} & \textbf{4.79} & \textbf{17.26} \\
            \midrule
            \multicolumn{8}{c}{\textbf{RTX PRO 6000 Blackwell (96\,GB)}} \\
            \cmidrule(lr){1-8}
            500 & $\pi^3$ & \textbf{0.01095} & 0.01529 & \underline{0.01312} & 0.5223 & 5.28 & \underline{28.28} \\
             & Speed3R & 0.01208 & \underline{0.01430} & 0.01319 & \underline{0.5249} & \textbf{35.59} & 33.25 \\
             & SAF3R & 0.01142 & 0.01572 & 0.01357 & 0.5230 & 21.23 & 33.01 \\
             \rowcolor{relayblue}
             & Relay3R & \underline{0.01124} & \textbf{0.01426} & \textbf{0.01275} & \textbf{0.5249} & \underline{25.29} & \textbf{17.29} \\
            \midrule
            1000 & $\pi^3$ & \textbf{0.00983} & 0.01387 & 0.01185 & 0.5150 & 2.85 & \underline{52.98} \\
             & Speed3R & 0.01128 & \textbf{0.01275} & 0.01202 & \textbf{0.5170} & \textbf{32.53} & 62.92 \\
             & SAF3R & \underline{0.00985} & 0.01351 & \underline{0.01168} & 0.5155 & 14.48 & 75.81 \\
             \rowcolor{relayblue}
             & Relay3R & 0.01010 & \underline{0.01289} & \textbf{0.01149} & \underline{0.5163} & \underline{17.32} & \textbf{30.83} \\
            \bottomrule
        \end{relaytabular}
    \par\smallskip
    \parbox{\linewidth}{\scriptsize OOM: the evaluation could not be completed within GPU memory.}
\end{table}

\section{Effect of input resolution}
\label{sec:supp_resolution}

Because higher image resolutions generate more tokens per frame, we check how Relay3R's speedup and memory savings scale across six input sizes on a 200-frame ScanNet sequence ($K=69$, one RTX 3090).
Median runtimes include input transfer together with camera and depth prediction, while excluding image preprocessing and model loading.
Network heads that directly predict 3D points or track points across images are turned off in both methods so the comparison isolates the shared camera-and-depth path.
The anchor-selection rule stays fixed across all resolutions, although the exact chosen frame indices can shift slightly with image size.

\begin{figure}[!htbp]
    \centering
    \includegraphics[width=\linewidth]{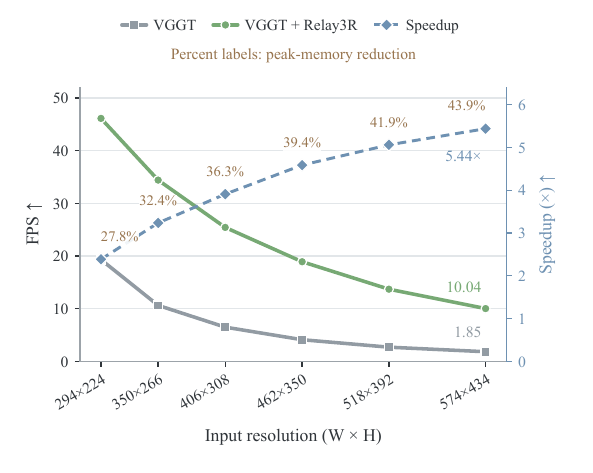}
    \caption{\textbf{Effect of input resolution relative to full VGGT.} Solid curves show throughput (FPS), the dashed curve shows speedup, and percentage labels give peak GPU memory reduction across six resolutions on one RTX 3090.}
    \label{fig:relay3r_resolution}
\end{figure}

As shown in Figure~\ref{fig:relay3r_resolution}, Relay3R delivers $2.39$--$5.44\times$ faster inference and 27.8--43.9\% lower peak GPU memory, with both gains growing steadily at higher resolutions where backbone attention becomes more expensive.
This experiment measures runtime and memory efficiency only, not reconstruction accuracy.

\section{Effect of the anchor budget}
\label{sec:supp_anchor_budget}

\begin{figure*}[!t]
    \centering
    \includegraphics[width=\textwidth]{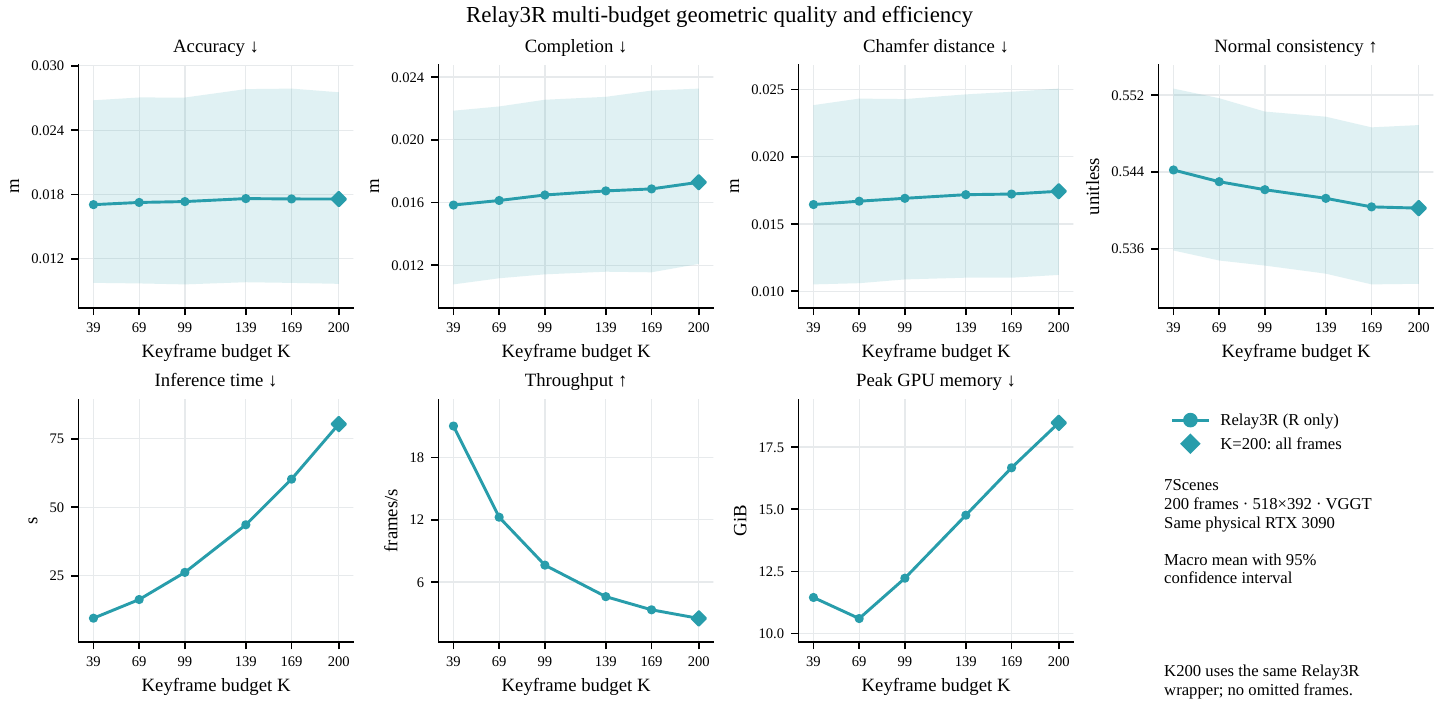}
    \caption{\textbf{Relay3R anchor budget: geometry and efficiency.}
    Complete 7Scenes test split, 200 frames, $518\times392$.
    Means give each sequence equal weight. Shaded bands are 95\% confidence
    intervals. Distances are in m. NC measures agreement between surface
    directions and has no unit. All measurements use the same RTX 3090.
    The diamond marks all-anchor Relay3R ($K=200$, depth-and-camera pipeline with
    optical flow loaded in memory), rather than native point-head VGGT.}
    \label{fig:relay3r_k_geometry_efficiency}
\end{figure*}

How many frames actually need to pass through the backbone?
Figure~\ref{fig:relay3r_k_geometry_efficiency} sweeps six anchor budgets, $K=39, 69, 99, 139, 169, 200$, across the full 7Scenes test split (200 frames per sequence at $518\times 392$ on one RTX 3090).
Only the anchor count $K$ changes; VGGT weights, anchor selection, geometric recovery, and evaluation remain identical.
Consecutive anchors stay at least two frames apart, relaxing to one frame when $K>100$.

Measured runtime covers input transfer, anchor selection, backbone inference, optical flow, camera and depth recovery, and CPU output conversion (excluding model loading, decoding/preprocessing, scoring, and file writes).
Sequence FPS equals $200/t_i$ from mean runtime $t_i$, memory is peak GPU allocation, and every sequence receives equal weight.
At $K=200$, all frames pass through the backbone using Relay3R's depth-and-camera pipeline (rather than native point-head VGGT), with the optical-flow model kept loaded in memory but not invoked.

Raising $K$ from 39 to 200 increases mean runtime more than eightfold, from 9.52 to 80.39\,s, yet mean Chamfer slightly worsens from 0.01645 to 0.01744\,m and NC drops from 0.5442 to 0.5402.
Peak GPU memory follows a U-shaped trend rather than rising monotonically: $K=69$ uses the least memory (10.61\,GiB), compared with 11.45\,GiB at $K=39$ and 18.47\,GiB at $K=200$, reflecting the balance between backbone memory (which grows with $K$) and relay buffers (which grow with the $N-K$ recovered frames).
Comparing each sequence directly against its own $K=200$ baseline, $K=39$ reduces Chamfer error by 5.247\% on average (95\% paired confidence interval: [3.220\%, 7.341\%]), improving 88.9\% of sequences and degrading 11.1\%.
Overall, sending every frame through the backbone is both far more expensive and unnecessary for better merged geometry.

\section{Temporal image similarity}
\label{sec:supp_frame_similarity}

\begin{figure*}[!t]
    \centering
    \includegraphics[width=\textwidth]{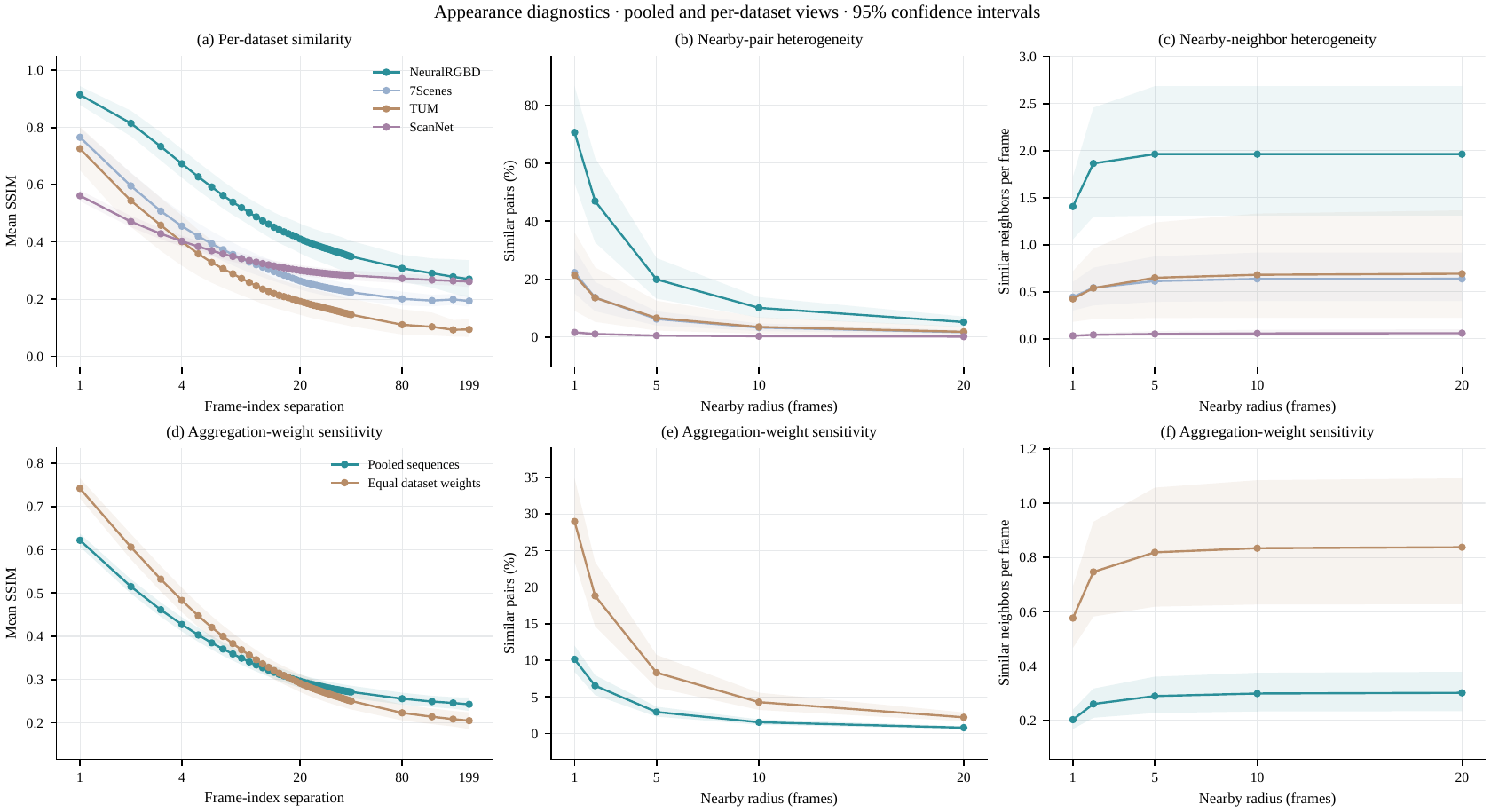}
    \caption{\textbf{Image similarity across datasets and averaging choices.}
    Top: per-dataset similarity at $\tau=0.90$, weighting every sequence equally within its dataset.
    Bottom: weighting every sequence equally versus giving all four datasets equal weight.
    Shaded bands show 95\% confidence intervals. Because sampling rates and scene content differ across datasets, these curves measure frame-index separation rather than elapsed physical time.}
    \label{fig:temporal_similarity_by_dataset}
\end{figure*}

To examine how repetitive adjacent video frames are across benchmarks, we measure visual similarity between nearby frames in NeuralRGBD, 7Scenes, TUM, and ScanNet using up to 200 evaluation frames per sequence without padding shorter clips.
Each frame is converted to grayscale ($0.299R+0.587G+0.114B$), resized to $160\times 120$ using a smooth Lanczos filter, and scaled to $[0,1]$.
We score pairwise resemblance using Structural Similarity (SSIM)~\cite{wang2004ssim} (higher means more visually similar), computed over $11\times 11$ Gaussian-weighted windows ($\sigma=1.5$, without sample-size correction, with standard constants $K_1=0.01$ and $K_2=0.03$), without aligning images or re-normalizing brightness per pair.

Two frames $i,j$ are counted as visually similar when their SSIM score satisfies $s_{ij}\ge\tau$.
We focus on $\tau=0.90$ and also check $0.80$, $0.85$, and $0.95$ across frame gaps $|i-j|\in\{1,\ldots,40,80,120,160,199\}$ whenever both frames exist.
Note that gaps count input frame positions rather than physical seconds: ScanNet samples every third source frame, whereas TUM retains its original frame stream.

For local windows $r\in\{1,2,5,10,20\}$, we compute the share of pairs within distance $0<|i-j|\le r$ exceeding $\tau$ as well as the average number of similar neighbours per frame.
Figure~\ref{fig:temporal_similarity_by_dataset} shows each dataset individually and compares equal-sequence averaging against equal-dataset averaging.

At $\tau=0.90$, the fraction of visually similar adjacent pairs varies dramatically across datasets: 1.60\% on ScanNet, 21.36\% on TUM, 22.25\% on 7Scenes, and 70.63\% on NeuralRGBD.
Averaging equally across all sequences gives 10.13\% for adjacent frames and 0.79\% within 20 frames; averaging equally across the four datasets gives 28.96\% and 2.21\%.
Thus, high visual repetition on NeuralRGBD does not generalize to every dataset.
Moreover, SSIM reflects image appearance---which is affected by texture, lighting, occlusion, and resizing---rather than 3D geometric redundancy.
These measurements motivate studying which frames need backbone processing, but do not decide which frames are geometrically redundant; Relay3R's anchor selector does not use SSIM.

\section{Long-range trajectory analysis}
\label{sec:supp_long_consistency}

\paragraph{Data and global alignment.}
Because Relay3R recovers non-anchor cameras locally from neighbouring anchors, the main paper tests whether pose errors drift over long sequences by comparing Full VGGT against VGGT+Relay3R on ScanNet and TUM at 500- and 1,000-frame limits.
We use dataset ScanNet poses and TUM motion-capture poses as ground-truth references, keeping shorter sequences at their natural lengths without padding.
Each full trajectory is aligned to its reference only once using a single global scale, rotation, and translation; no per-segment realignment is performed, so any long-range drift remains fully visible.

\paragraph{Errors over frame gaps and sequence stages.}
To see how errors behave across both short and long intervals, we measure relative motion error (RPE) at frame gaps of $1, 10, 30, 50, 100, 200, 400$ whenever both endpoint frames have valid reference poses.
Within each sequence and gap, we compute the root-mean-square error (RMSE) and then average equally over all sequences long enough to cover that gap.
To check whether error builds up over time, the sequence-progress curves split each trajectory into ten equal segments (each with at least three valid reference poses) and plot position RMSE and rotation error relative to the first valid pose.
We also compute overall position error (ATE) inside non-overlapping 100-frame windows containing at least 20 valid reference poses.

\paragraph{Trajectory stretching and shrinking.}
For each complete 100-frame window, we check geometric scale stability using two ratios.
The path-length ratio divides the total predicted camera travel distance by the reference travel distance (requiring valid references throughout and a reference path longer than 0.1\,m).
The 10-frame step ratio compares the root-mean-square camera displacement between frames ten steps apart against the reference (requiring at least 20 valid pairs and a reference displacement above 0.02\,m).
Windows failing these checks are excluded.
For each sequence, we average the absolute percentage deviation of each ratio from 1, plotting one sequence mean per point with all outliers kept.
Because noisy frame-to-frame jitter can also lengthen a path, these ratios capture both global scale drift and local position fluctuations.

\section{Whole-scene and per-frame geometry}
\label{sec:supp_mechanism_diagnostics}

\begin{figure*}[!t]
    \centering
    \includegraphics[width=0.87\textwidth]{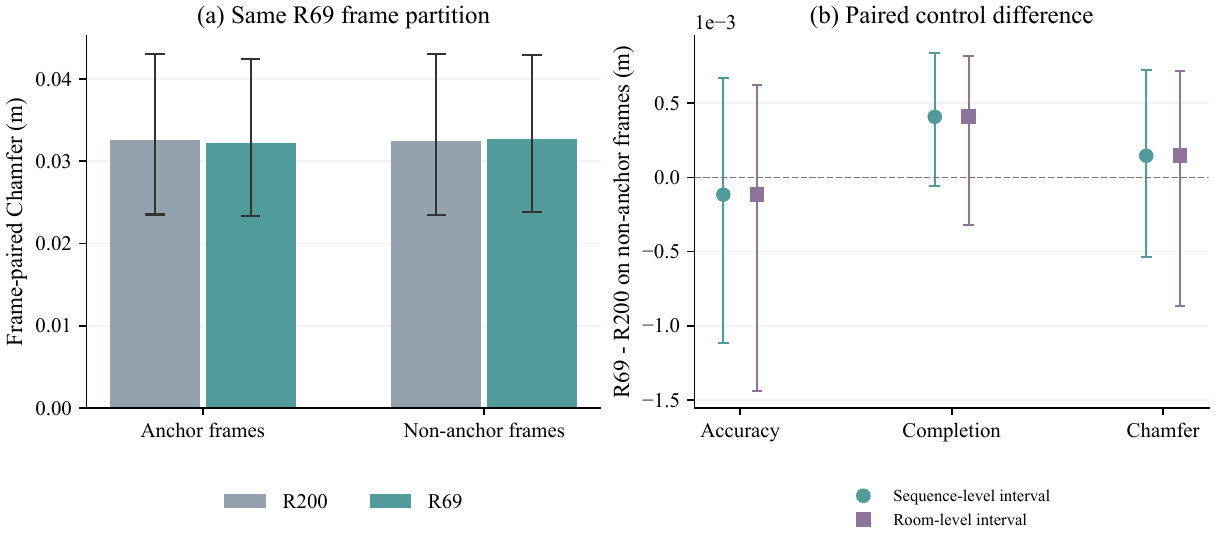}
    \caption{\textbf{Per-frame geometry with the same point-construction method.}
    (a) Both settings use the same 69 anchors to group frames. Bars are
    sequence means; whiskers show 95\% confidence intervals.
    (b) Differences on the same remaining frames
    ($K=69$ minus $K=200$; negative is better). The two markers show 95\%
    confidence intervals when uncertainty is calculated across sequences
    or across rooms.}
    \label{fig:supp_frame_paired_geometry}
\end{figure*}

\paragraph{Does a better merged cloud mean better individual frames?}

In Sec.~\ref{sec:supp_anchor_budget}, reducing VGGT anchors ($K=69$ vs.\ $K=200$) lowers merged-cloud Chamfer on 7Scenes, but does each individual recovered frame also improve?
We compare the exact same Fig.~\ref{fig:relay3r_k_geometry_efficiency} 7Scenes runs ($200$ frames, $518\times 392$, depth-and-camera pipeline), partitioning both by the same 69 anchors into \emph{anchors} and \emph{remaining frames}.

\paragraph{Evaluation protocol.}
Each sequence is aligned once to the reference scene without per-frame realignment.
Before merging, each frame is scored against its own reference depth-and-camera unprojection inside the central $224\times 224$ valid crop, averaged within each group and sequence with equal sequence weight.

\begin{table}[!t]
    \centering
    \caption{Merged-scene vs.\ per-frame Chamfer (m$\downarrow$) on the exact Fig.~\ref{fig:relay3r_k_geometry_efficiency} 7Scenes runs ($518\times 392$, depth-and-camera pipeline).}
    \label{tab:supp_frame_paired_chamfer}
    \footnotesize
    \setlength{\tabcolsep}{4pt}
    \begin{tabular}{lrr}
        \toprule
        Evaluation / frame group & $K=200$ (all) & $K=69$ (Relay3R) \\
        \midrule
        Merged cloud / all (Fig.~\ref{fig:relay3r_k_geometry_efficiency}) & 0.01744 & 0.01670 \\
        \cmidrule(lr){1-3}
        Individual frames / anchors & 0.03251 & 0.03218 \\
        Individual frames / remaining & 0.03250 & 0.03264 \\
        Individual frames / all & 0.03250 & 0.03248 \\
        \bottomrule
    \end{tabular}
\end{table}

\paragraph{Findings and interpretation.}
Row~1 of Table~\ref{tab:supp_frame_paired_chamfer} reproduces Fig.~\ref{fig:relay3r_k_geometry_efficiency}'s merged Chamfer ($-4.25\%$ at $K=69$).
Rows~2--4 score single frames before merging---roughly doubling absolute error without multi-view fill---with a slight $+0.45\%$ rise on remaining frames (Fig.~\ref{fig:supp_frame_paired_geometry}; mean paired difference $+0.000146$\,m, 95\% CI $[-0.000537,\,0.000722]$\,m, spanning zero for all groups).
Thus, a cleaner merged cloud does not imply every individual recovered frame outperforms full-backbone prediction.

\section{Interpolation versus image-guided camera recovery}
\label{sec:supp_scannet_interpolation}

\begin{figure*}[!t]
    \centering
    \includegraphics[width=0.87\textwidth]{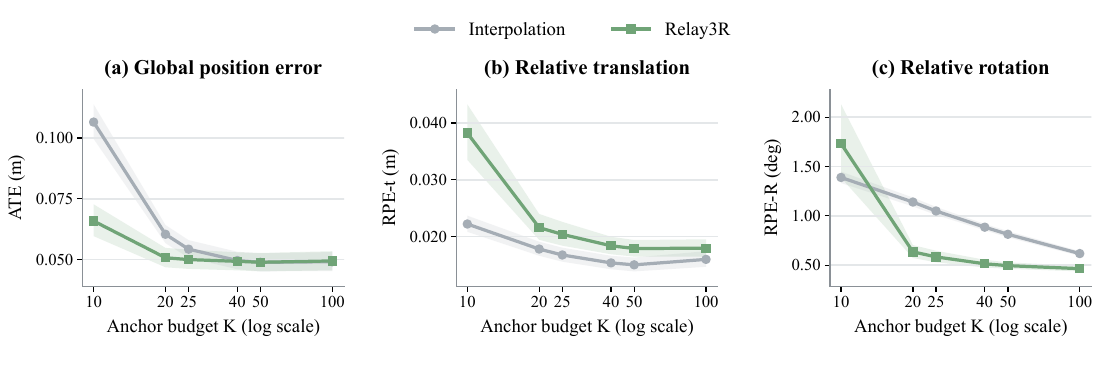}
    \caption{\textbf{ScanNet camera recovery with shared predicted anchors.}
    Motion-balanced anchors are shared on 200-frame clips.
    Lines are sequence means; bands are 95\% confidence intervals.
    Anchor count $K$ is shown on a logarithmic axis. Lower is better.}
    \label{fig:supp_scannet_interpolation}
\end{figure*}

\paragraph{Why compare against pose interpolation?}
A natural question is whether Relay3R's image-guided camera recovery actually outperforms simply interpolating camera poses between neighbouring anchors.
We test this directly on 98 ScanNet clips of exactly 200 chronologically ordered frames (excluding shorter clips).
The interpolation baseline moves the camera centre along a straight line and rotates it along the shortest angular path using frame-index weights alone.
Relay3R instead uses the omitted frames' image pixels matched to 3D points from both neighbouring anchors (Algorithm~\ref{alg:camera_recovery}).
Across six anchor budgets $K\in\{10, 20, 25, 40, 50, 100\}$, both methods share the exact same anchor frames, VGGT weights, $518\times 392$ inputs, and predicted anchor cameras from one backbone pass.

\paragraph{Evaluation protocol.}
Following the main paper, each full trajectory is aligned once to the ground-truth trajectory with one shared rotation, translation, and scale, without per-frame alignment.
We report global position error (ATE) and frame-to-frame motion error (RPE-$t$ and RPE-$R$), weighting every sequence equally and pairing sequences across methods with 95\% confidence intervals.

\begin{table}[!t]
    \centering
    \caption{ScanNet interpolation and Relay3R with identical predicted
    anchors. ATE/RPE-$t$: m; RPE-$R$: degrees. Bold marks the lower mean
    for each anchor count $K$, not statistical significance.}
    \label{tab:supp_scannet_interpolation}
    \footnotesize
    \begin{relaytabular}{\linewidth}{5}{rlrrr}
        \toprule
        $K$ & Recovery & ATE$\downarrow$ & RPE-$t$$\downarrow$ & RPE-$R$$\downarrow$ \\
        \midrule
10 & Interpolation & 0.106535 & \textbf{0.022236} & \textbf{1.389081} \\
\rowcolor{relayblue}
10 & Relay3R & \textbf{0.065886} & 0.038215 & 1.732606 \\
\cmidrule(lr){1-5}
20 & Interpolation & 0.060444 & \textbf{0.017839} & 1.139616 \\
\rowcolor{relayblue}
20 & Relay3R & \textbf{0.050786} & 0.021603 & \textbf{0.635182} \\
\cmidrule(lr){1-5}
25 & Interpolation & 0.054319 & \textbf{0.016797} & 1.049081 \\
\rowcolor{relayblue}
25 & Relay3R & \textbf{0.050042} & 0.020417 & \textbf{0.583855} \\
\cmidrule(lr){1-5}
40 & Interpolation & 0.049667 & \textbf{0.015408} & 0.885221 \\
\rowcolor{relayblue}
40 & Relay3R & \textbf{0.049318} & 0.018413 & \textbf{0.513931} \\
\cmidrule(lr){1-5}
50 & Interpolation & \textbf{0.048907} & \textbf{0.015061} & 0.812997 \\
\rowcolor{relayblue}
50 & Relay3R & 0.048941 & 0.017936 & \textbf{0.495321} \\
\cmidrule(lr){1-5}
100 & Interpolation & \textbf{0.049163} & \textbf{0.016024} & 0.617576 \\
\rowcolor{relayblue}
100 & Relay3R & 0.049491 & 0.017982 & \textbf{0.464799} \\
        \bottomrule
    \end{relaytabular}
\end{table}

\paragraph{Results and trade-offs.}
As shown in Figure~\ref{fig:supp_scannet_interpolation} and Table~\ref{tab:supp_scannet_interpolation}, using the omitted images pays off most clearly when anchors are sparse: Relay3R lowers mean ATE by 38.16\%, 15.98\%, and 7.87\% at $K=10, 20, 25$, with 95\% confidence intervals strictly below zero.
At $K=40$ and $50$, global ATE differences are statistically indistinguishable from zero; at very dense anchors ($K=100$), interpolation has a tiny ATE edge (0.000328\,m).
For frame-to-frame rotation (RPE-$R$), image-guided recovery clearly beats interpolation for all $K \ge 20$, though it is noisier at extreme sparsity ($K=10$).
Conversely, smooth straight-line interpolation produces lower frame-to-frame translation error (RPE-$t$) at every budget because image-based PnP introduces slight per-frame translation jitter.
Overall, observing omitted frames via image matches significantly improves global trajectory accuracy under sparse anchors and improves rotation tracking across practical budgets, while involving a clear trade-off in local translation smoothness.

\paragraph{Fallback poses and scope.}
At the sparsest budget ($K=10$), 3.82\% of non-anchor camera solves fail quality checks and keep Relay3R's interpolated fallback pose (which uses SVD-projected rotation blending rather than shortest-path angular interpolation).
All fallback frames remain included in the reported averages whenever a valid reference exists; no failures or outliers are discarded.
This study evaluates camera pose accuracy only, not dense geometry or runtime.

\section{Runtime and memory by processing stage}
\label{sec:supp_stage_profile}

\begin{table*}[!t]
\centering
\caption{VGGT-based Relay3R by stage on three 7Scenes sequences (\texttt{chess/seq-03}, \texttt{office/seq-09}, \texttt{stairs/seq-04}; 200 frames, $K=69$, RTX 3090). Time and entry allocation are sequence means; peaks and increases are maxima (GiB, non-additive).}
\label{tab:supp_stage_profile}
\footnotesize
\begin{relaytabular}{\textwidth}{7}{lrrrrrr}
\toprule
Stage & Time (s) & Share (\%) & Entry alloc. & Alloc. peak & Max. increase & Reserved peak \\
\midrule
Anchor selection & 0.0236 & 0.16 & 4.734 & 4.735 & 0.000 & 5.111 \\
Optical flow & 1.3135 & 8.76 & 5.188 & 7.800 & 2.612 & 8.369 \\
Reconstruction model and interface & 12.3412 & 82.31 & 5.900 & 10.332 & 4.429 & 15.299 \\
Initial camera estimates & 0.0020 & 0.01 & 6.123 & 6.126 & 0.000 & 15.299 \\
Building image-to-3D matches & 0.0040 & 0.03 & 6.123 & 6.625 & 0.499 & 15.299 \\
Camera estimation & 0.2310 & 1.54 & 6.125 & 6.133 & 0.005 & 15.299 \\
Transforming anchor geometry & 0.0635 & 0.42 & 6.281 & 10.608 & 4.323 & 15.305 \\
Per-pixel depth recovery & 0.0690 & 0.46 & 7.472 & 9.724 & 2.248 & 15.307 \\
Copying recovered outputs to CPU & 0.1854 & 1.23 & 7.879 & 7.883 & 0.000 & 15.307 \\
Combining all 3D points & 0.4418 & 2.95 & 7.879 & 7.883 & 0.000 & 15.307 \\
Formatting final CPU outputs & 0.1834 & 1.22 & 5.348 & 5.351 & 0.000 & 15.307 \\
Other coordination & 0.1356 & 0.90 & 8.176 & 8.180 & 0.454 & 15.307 \\
\bottomrule
\end{relaytabular}
\end{table*}

\begin{table*}[!t]
    \centering
    \caption{ScanNet pose and efficiency: VGGT family. Evaluation split: 100 sequences. ATE/RPE-t: metres; RPE-R: degrees.}
    \label{tab:supp_full_scannet_vggt}
    \footnotesize
    \renewcommand{\arraystretch}{1.0}
    \begin{relaytabular}{\textwidth}{7}{rlccccc}
        \toprule
        $N$ & Method & ATE$\downarrow$ & RPE-t$\downarrow$ & RPE-R$\downarrow$ & FPS$\uparrow$ & Mem.$\downarrow$ \\
        \midrule
        \multicolumn{7}{c}{RTX 3090 (24 GB)} \\
        \midrule
        100 & VGGT & \underline{0.03715} & \underline{0.01596} & \textbf{0.4020} & 3.32 & 11.33 \\
         & FastVGGT & 0.03735 & 0.01777 & 0.4432 & 4.27 & \textbf{8.31} \\
         & FasterVGGT & 0.04143 & 0.01761 & 0.4565 & \underline{10.26} & 10.60 \\
         & Co-Me & 0.05197 & 0.03254 & 0.6923 & 6.63 & 9.82 \\
        \rowcolor{relayblue}
         & Relay3R & \textbf{0.03680} & \textbf{0.01526} & \underline{0.4204} & \textbf{14.09} & \underline{8.48} \\
        \midrule
        200 & VGGT & 0.05103 & \underline{0.02082} & \textbf{0.4735} & 2.62 & 17.96 \\
         & FastVGGT & \underline{0.04983} & 0.02186 & 0.5078 & 5.20 & \underline{14.46} \\
         & FasterVGGT & 0.06082 & 0.02376 & 0.5869 & \underline{7.51} & 17.27 \\
         & Co-Me & 0.07648 & 0.04839 & 0.9475 & 7.03 & 15.64 \\
        \rowcolor{relayblue}
         & Relay3R & \textbf{0.04933} & \textbf{0.01799} & \underline{0.4789} & \textbf{12.56} & \textbf{10.59} \\
        \midrule
        \multicolumn{7}{c}{RTX PRO 6000 Blackwell (96 GB)} \\
        \midrule
        500 & VGGT & 0.07663 & 0.02783 & 0.6098 & 6.27 & 37.89 \\
         & FastVGGT & \textbf{0.07044} & \underline{0.02663} & \textbf{0.5824} & 16.14 & \underline{32.91} \\
         & FasterVGGT & 0.08561 & 0.03187 & 0.7352 & 13.74 & 40.51 \\
         & Co-Me & 0.12111 & 0.07485 & 1.8407 & \underline{18.19} & 33.11 \\
        \rowcolor{relayblue}
         & Relay3R & \underline{0.07070} & \textbf{0.02177} & \underline{0.5953} & \textbf{30.75} & \textbf{19.08} \\
        \midrule
        1000 & VGGT & 0.10379 & 0.03670 & 0.8584 & 4.12 & 71.07 \\
         & FastVGGT & \textbf{0.08237} & \underline{0.03150} & \textbf{0.7086} & \underline{12.59} & 63.64 \\
         & FasterVGGT & -- & -- & -- & -- & OOM \\
         & Co-Me & 0.19389 & 0.10473 & 2.4452 & 12.51 & \underline{62.21} \\
        \rowcolor{relayblue}
         & Relay3R & \underline{0.08287} & \textbf{0.02797} & \underline{0.7238} & \textbf{23.71} & \textbf{33.36} \\
        \bottomrule
    \end{relaytabular}
    \par\smallskip
    \parbox{\textwidth}{\scriptsize N is the frame cap; shorter sequences are retained. Memory: GiB. Bold/underline: best/second within each frame cap (ties at displayed precision). FasterVGGT at 1000 frames did not complete the full split after a capacity OOM. An em dash means unavailable; OOM is not a complete-cohort result.}
\end{table*}

\paragraph{Where do time and memory go?}
Table~\ref{tab:supp_stage_profile} profiles VGGT-based Relay3R on one RTX 3090 over three representative 200-frame 7Scenes sequences (\texttt{chess/seq-03}, \texttt{office/seq-09}, \texttt{stairs/seq-04}; $K=69$, $518\times 392$), following the same runtime and GPU-memory measurement as Table~\ref{tab:supp_direct_recovery_performance} (which averages all 18 test sequences).

\paragraph{Headline breakdown.}
Across these three sequences, a 200-frame run averages 14.9941\,s with peak allocated and reserved GPU memory of 10.608 and 15.307\,GiB, respectively, and 0.605\,GiB of final CPU output arrays.
Despite cutting backbone inputs by two thirds, the frozen backbone still takes 82.31\% of runtime (12.3412\,s); optical flow takes 8.76\% (1.3135\,s), and all geometric recovery steps combined take under 2.5\% (camera 1.54\%, transform 0.42\%, depth 0.46\%).
Stage times are non-overlapping sequence means.

\begin{table*}[!t]
    \centering
    \caption{TUM pose and efficiency: VGGT family. Evaluation split: eight sequences. ATE/RPE-t: metres; RPE-R: degrees.}
    \label{tab:supp_full_tum_vggt}
    \footnotesize
    \renewcommand{\arraystretch}{0.96}
    \begin{relaytabular}{\textwidth}{7}{rlccccc}
        \toprule
        $N$ & Method & ATE$\downarrow$ & RPE-t$\downarrow$ & RPE-R$\downarrow$ & FPS$\uparrow$ & Mem.$\downarrow$ \\
        \midrule
        \multicolumn{7}{c}{RTX 3090 (24 GB)} \\
        \midrule
        100 & VGGT & \textbf{0.00841} & \textbf{0.00741} & \textbf{0.2585} & 3.51 & 11.33 \\
         & FastVGGT & \underline{0.00873} & \underline{0.00788} & 0.2682 & \underline{5.13} & \textbf{8.31} \\
         & FasterVGGT & 0.01003 & 0.00796 & 0.2851 & 4.02 & 10.60 \\
         & Co-Me & 0.01912 & 0.01335 & 0.3228 & 4.98 & 9.82 \\
        \rowcolor{relayblue}
         & Relay3R & 0.00906 & 0.00797 & \underline{0.2664} & \textbf{11.48} & \underline{8.50} \\
        \midrule
        200 & VGGT & \textbf{0.01164} & \textbf{0.00857} & \textbf{0.2708} & 2.62 & 17.97 \\
         & FastVGGT & 0.01234 & 0.00931 & 0.2784 & 4.04 & \underline{14.46} \\
         & FasterVGGT & 0.01420 & 0.00942 & 0.2915 & \underline{7.02} & 17.27 \\
         & Co-Me & 0.02426 & 0.01719 & 0.3519 & 6.42 & 15.64 \\
        \rowcolor{relayblue}
         & Relay3R & \underline{0.01220} & \underline{0.00920} & \underline{0.2774} & \textbf{7.33} & \textbf{10.62} \\
        \midrule
        \multicolumn{7}{c}{RTX PRO 6000 Blackwell (96 GB)} \\
        \midrule
        500 & VGGT & \textbf{0.01434} & \textbf{0.00889} & \textbf{0.2897} & 5.82 & 37.89 \\
         & FastVGGT & 0.01575 & \underline{0.00981} & \underline{0.2989} & 15.93 & \underline{32.91} \\
         & FasterVGGT & 0.01905 & 0.00992 & 0.3111 & 12.89 & 40.51 \\
         & Co-Me & 0.02585 & 0.01703 & 0.3806 & \underline{17.46} & 33.11 \\
        \rowcolor{relayblue}
         & Relay3R & \underline{0.01443} & 0.01004 & 0.3085 & \textbf{29.65} & \textbf{19.08} \\
        \midrule
        1000 & VGGT & \underline{0.01834} & \textbf{0.00940} & \textbf{0.2937} & 3.45 & 71.07 \\
         & FastVGGT & 0.02015 & 0.01005 & 0.3047 & \underline{10.84} & 63.64 \\
         & FasterVGGT & -- & -- & -- & -- & OOM \\
         & Co-Me & 0.03599 & 0.01970 & 0.4334 & 10.74 & \underline{62.21} \\
        \rowcolor{relayblue}
         & Relay3R & \textbf{0.01638} & \underline{0.00963} & \underline{0.3033} & \textbf{21.12} & \textbf{33.35} \\
        \bottomrule
    \end{relaytabular}
    \par\smallskip
    \parbox{\textwidth}{\scriptsize N is the frame cap; shorter sequences are retained. Memory: GiB. Bold/underline: best/second within each frame cap (ties at displayed precision). FasterVGGT at 1000 frames completed 5/8 sequences; three ran out of memory. An em dash means unavailable; OOM is not a complete-cohort result.}
\end{table*}

\paragraph{How to read the GPU memory columns.}
\emph{Allocated memory} is GPU memory actively holding model weights and live tensors; \emph{reserved memory} also includes free cache blocks held by PyTorch for reuse.
For each stage, Table~\ref{tab:supp_stage_profile} reports entry memory, stage peak, and peak increase $\max(0, M_{\mathrm{peak}}-M_{\mathrm{entry}})$.
Because inputs, models, and earlier results stay resident across stages---for example, optical-flow outputs remain in memory while VGGT~\cite{wang2025vggt} runs---stage increases are not isolated costs, and overall peak memory is the single highest point during execution rather than the sum of stage peaks.

\section{Additional VGGT-family comparisons}
\label{sec:supp_vggt_comparisons}

To complement the 7Scenes benchmark in the main paper, Tables~\ref{tab:supp_full_scannet_vggt}, \ref{tab:supp_full_tum_vggt}, and~\ref{tab:supp_full_neuralrgbd_vggt} extend the VGGT-family comparison across ScanNet, TUM, and NeuralRGBD at sequence limits of 100, 200, 500, and 1,000 frames.
ScanNet and TUM evaluate camera poses (ATE, RPE-$t$, RPE-$R$), while NeuralRGBD evaluates dense 3D reconstruction against points unprojected from dataset depth and poses.
Every sequence receives equal weight, and sequences shorter than the cap retain their actual frame count.

VGGT, FastVGGT, FasterVGGT, and Relay3R take $518\times 392$ inputs, whereas Co-Me uses $504\times 378$ to satisfy its $3\times 3$ patch grouping; methods also differ in which internal output heads they execute.
These tables therefore compare each method in its complete configured form rather than enforcing identical inputs and internal branches.
The 100/200-frame (RTX 3090) and 500/1,000-frame (RTX PRO 6000 Blackwell) results are grouped by GPU, with bold and underlined entries ranked within each frame cap (unavailable and OOM entries are marked explicitly).
On the 500- and 1,000-frame Blackwell runs, Relay3R achieves the highest throughput and lowest peak memory across all three benchmarks, plus the best NeuralRGBD Chamfer and 1,000-frame TUM ATE.

\begin{table*}[!t]
    \centering
    \caption{NeuralRGBD reconstruction: VGGT family. Evaluation split: nine sequences. Distances are in metres; NC is unitless.}
    \label{tab:supp_full_neuralrgbd_vggt}
    \footnotesize
    \renewcommand{\arraystretch}{0.94}
    \begin{relaytabular}{\textwidth}{8}{rlcccccc}
        \toprule
        $N$ & Method & Acc.$\downarrow$ & Comp.$\downarrow$ & CD$\downarrow$ & NC$\uparrow$ & FPS$\uparrow$ & Mem.$\downarrow$ \\
        \midrule
        \multicolumn{8}{c}{RTX 3090 (24 GB)} \\
        \midrule
        100 & VGGT & \underline{0.01378} & 0.02060 & 0.01719 & 0.5565 & 3.49 & 11.33 \\
         & VGGT (D+C) & \textbf{0.01254} & 0.01944 & \textbf{0.01599} & 0.5547 & 3.83 & 11.33 \\
         & FastVGGT & 0.01447 & \underline{0.01892} & 0.01669 & 0.5614 & 4.00 & \textbf{8.31} \\
         & FasterVGGT & 0.01766 & 0.01972 & 0.01869 & \textbf{0.5764} & 4.70 & 10.72 \\
         & Co-Me & 0.04278 & 0.02994 & 0.03636 & \underline{0.5738} & \underline{9.31} & 9.82 \\
        \rowcolor{relayblue}
         & Relay3R & 0.01406 & \textbf{0.01879} & \underline{0.01642} & 0.5579 & \textbf{13.09} & \underline{8.48} \\
        \midrule
        200 & VGGT & \underline{0.01065} & 0.01315 & 0.01190 & 0.5217 & 2.54 & 17.96 \\
         & VGGT (D+C) & \textbf{0.00980} & 0.01234 & \textbf{0.01107} & 0.5180 & 2.40 & 17.97 \\
         & FastVGGT & 0.01266 & \underline{0.01209} & 0.01238 & 0.5209 & 4.80 & \underline{14.46} \\
         & FasterVGGT & 0.01725 & 0.01321 & 0.01523 & \underline{0.5223} & 6.40 & 17.40 \\
         & Co-Me & 0.05501 & 0.02005 & 0.03753 & \textbf{0.5359} & \underline{7.09} & 15.64 \\
        \rowcolor{relayblue}
         & Relay3R & 0.01147 & \textbf{0.01191} & \underline{0.01169} & 0.5195 & \textbf{12.67} & \textbf{10.58} \\
        \midrule
        \multicolumn{8}{c}{RTX PRO 6000 Blackwell (96 GB)} \\
        \midrule
        500 & VGGT & 0.01165 & 0.01002 & 0.01084 & 0.5022 & 5.84 & 37.89 \\
         & VGGT (D+C) & \textbf{0.01141} & 0.00888 & \underline{0.01015} & 0.5010 & 5.31 & 37.89 \\
         & FastVGGT & 0.01526 & \underline{0.00871} & 0.01198 & 0.5043 & 13.14 & \underline{32.91} \\
         & FasterVGGT & 0.02382 & 0.01082 & 0.01732 & \underline{0.5117} & 10.97 & 40.63 \\
         & Co-Me & 0.04409 & 0.01469 & 0.02939 & \textbf{0.5166} & \underline{16.02} & 33.11 \\
        \rowcolor{relayblue}
         & Relay3R & \underline{0.01159} & \textbf{0.00832} & \textbf{0.00995} & 0.5007 & \textbf{26.21} & \textbf{19.08} \\
        \midrule
        1000 & VGGT & 0.05181 & 0.02395 & 0.03788 & 0.5181 & 3.20 & 71.07 \\
         & VGGT (D+C) & 0.03548 & 0.01648 & 0.02598 & \underline{0.5196} & 3.01 & 71.07 \\
         & FastVGGT & \underline{0.02190} & \underline{0.01468} & \underline{0.01829} & 0.5149 & \underline{9.69} & 63.64 \\
         & FasterVGGT & -- & -- & -- & -- & -- & OOM \\
         & Co-Me & 0.04506 & 0.01935 & 0.03221 & \textbf{0.5275} & 9.37 & \underline{62.21} \\
        \rowcolor{relayblue}
         & Relay3R & \textbf{0.01630} & \textbf{0.01462} & \textbf{0.01546} & 0.5128 & \textbf{18.52} & \textbf{33.37} \\
        \bottomrule
    \end{relaytabular}
    \par\vspace{2pt}
    \parbox{\textwidth}{\scriptsize N is the frame cap; shorter sequences are retained. Memory: GiB. Bold/underline: best/second within each frame cap (ties at displayed precision). D+C: depth/camera point construction (FPS includes depth unprojection). FasterVGGT at 1000 frames completed 2/9 sequences; seven ran out of memory. An em dash means unavailable; OOM is not a complete-cohort result.}
\end{table*}

\section{Relay3R with \texorpdfstring{$\pi^3$}{pi3} on NeuralRGBD}
\label{sec:supp_pi3_validation}

\begin{table*}[!t]
    \centering
    \caption{Paired $\pi^3$ and $\pi^3$ plus Relay3R results on NeuralRGBD. All nine sequences; distances are in metres and NC is unitless.}
    \label{tab:supp_pi3_paired_reconstruction}
    \footnotesize
    \renewcommand{\arraystretch}{0.95}
    \begin{relaytabular}{\textwidth}{8}{rlcccccc}
        \toprule
        $N$ & Method & Acc.$\downarrow$ & Comp.$\downarrow$ & CD$\downarrow$ & NC$\uparrow$ & FPS$\uparrow$ & Mem.$\downarrow$ \\
        \midrule
        \multicolumn{8}{c}{NeuralRGBD --- RTX 3090 (24 GB)} \\
        \midrule
        100 & $\pi^3$ & \textbf{0.01244} & 0.01773 & \textbf{0.01509} & 0.5618 & 4.20 & 8.52 \\
        \rowcolor{relayblue}
         & $\pi^3$ + Relay3R & 0.01357 & \textbf{0.01749} & 0.01553 & \textbf{0.5670} & \textbf{15.14} & \textbf{6.46} \\
        \midrule
        200 & $\pi^3$ & \textbf{0.00987} & 0.01155 & \textbf{0.01071} & 0.5191 & 2.38 & 13.46 \\
        \rowcolor{relayblue}
         & $\pi^3$ + Relay3R & 0.01098 & \textbf{0.01138} & 0.01118 & \textbf{0.5205} & \textbf{11.97} & \textbf{9.22} \\
        \midrule
        \multicolumn{8}{c}{NeuralRGBD --- RTX PRO 6000 Blackwell (96 GB)} \\
        \midrule
        500 & $\pi^3$ & \textbf{0.00964} & 0.00844 & \textbf{0.00904} & 0.4972 & 5.36 & 28.28 \\
        \rowcolor{relayblue}
         & $\pi^3$ + Relay3R & 0.01055 & \textbf{0.00823} & 0.00939 & \textbf{0.4990} & \textbf{25.57} & \textbf{17.29} \\
        \midrule
        1000 & $\pi^3$ & \textbf{0.01264} & \textbf{0.01439} & \textbf{0.01351} & 0.5019 & 2.88 & 52.98 \\
        \rowcolor{relayblue}
         & $\pi^3$ + Relay3R & 0.01358 & 0.01445 & 0.01401 & \textbf{0.5037} & \textbf{17.48} & \textbf{30.84} \\
        \bottomrule
    \end{relaytabular}
    \par\vspace{2pt}
    \parbox{\textwidth}{\scriptsize N is the frame cap; shorter sequences are retained. Memory: GiB. Bold marks the better value within each Full/Relay3R pair, including ties at the displayed precision. Every paired group covers its complete evaluation split.}
\end{table*}

To test Relay3R beyond VGGT on dense reconstruction, Table~\ref{tab:supp_pi3_paired_reconstruction} compares full $\pi^3$ against $\pi^3$+Relay3R across all nine NeuralRGBD sequences at 100--200 frames (RTX 3090) and 500--1,000 frames (RTX PRO 6000 Blackwell; $574\times 434$), isolating Relay3R's effect on the same frozen $\pi^3$ backbone.

On the 500- and 1,000-frame Blackwell runs, Relay3R speeds up $\pi^3$ by $4.77\times$ and $6.06\times$ (from 5.36 to 25.57\,FPS and from 2.88 to 17.48\,FPS) and reduces peak GPU memory by 38.9\% and 41.8\% (from 28.28 to 17.29\,GiB and from 52.98 to 30.84\,GiB).
Normal consistency improves slightly across all four frame limits and Completion improves at 100, 200, and 500 frames, while Chamfer increases modestly by 3.86\% and 3.70\% at 500 and 1,000 frames.

\section{Additional qualitative comparisons}
\label{sec:supp_qualitative}

We visually compare original methods against the same methods + Relay3R on additional sequences using identical inputs (labels include optical flow for Relay3R).

\paragraph{Dense 3D point clouds.}
Figure~\ref{fig:supp_paired_clouds} shows four pairs: $\pi^3$ on two 1,000-frame 7Scenes scenes (\texttt{heads/seq-01}, \texttt{redkitchen/seq-12}), and FasterVGGT and Co-Me on two 200-frame NeuralRGBD scenes (\texttt{complete\_kitchen}, \texttt{breakfast\_room}, unprojected from predicted depth and cameras). Each Relay3R cloud is aligned once to its baseline, preserving scene structure at $3.03\times$--$6.20\times$ speedup and 39--42\% less memory.

\paragraph{Camera trajectories.}
Figure~\ref{fig:supp_paired_trajectories} compares VGGT and $\pi^3$ on 500--1,000-frame ScanNet and TUM clips under matched views and scales: VGGT on \texttt{scene0736\_00} (500 frames) and \texttt{fr3/sitting\_rpy} (817 frames), and $\pi^3$ on \texttt{scene0744\_00} and \texttt{fr3/sitting\_halfsphere} (1,000 frames). Adding Relay3R closely preserves global path geometry, loop turns, and physical scale at $5.04\times$--$6.53\times$ speedup and 42--52\% less memory.

\clearpage
\twocolumn[{%
\noindent
\begin{minipage}{\textwidth}
    \centering
    \captionsetup{hypcap=false}
    \includegraphics[width=0.98\textwidth]{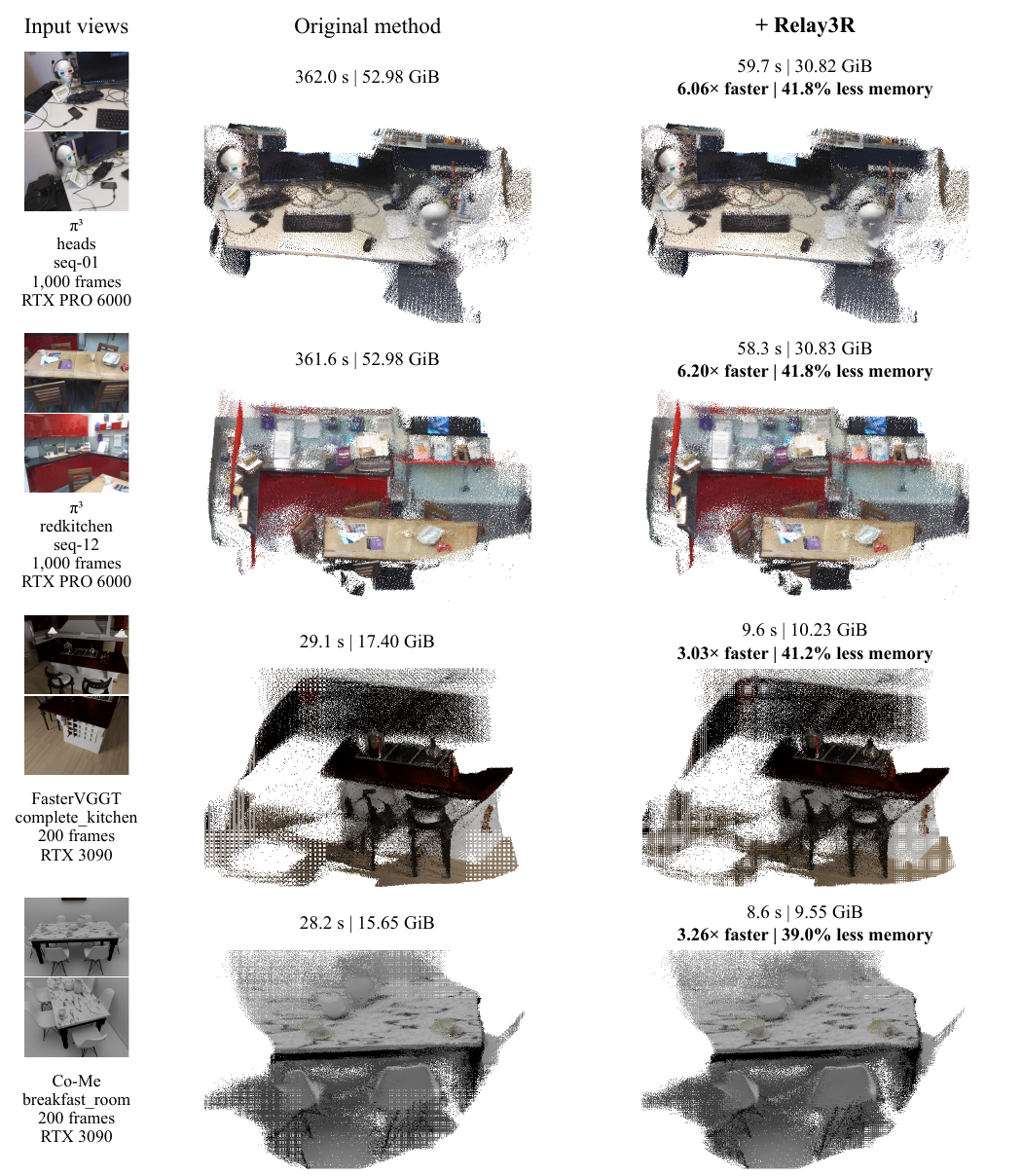}
    \captionof{figure}{\textbf{Point-cloud comparisons with lower inference cost.}
    Each row compares an original method against the same method + Relay3R on identical input frames, with sampled input views on the left. Paired clouds share the same central pixel crop, point budget, camera view, and screen bounds. Labels report runtime (seconds) and peak GPU memory (GiB) on the indicated GPU (including optical flow for Relay3R); costs are comparable within each pair rather than across rows.}
    \label{fig:supp_paired_clouds}
\end{minipage}
}]

\clearpage
\twocolumn[{%
\noindent
\begin{minipage}{\textwidth}
    \centering
    \captionsetup{hypcap=false}
    \includegraphics[width=\textwidth]{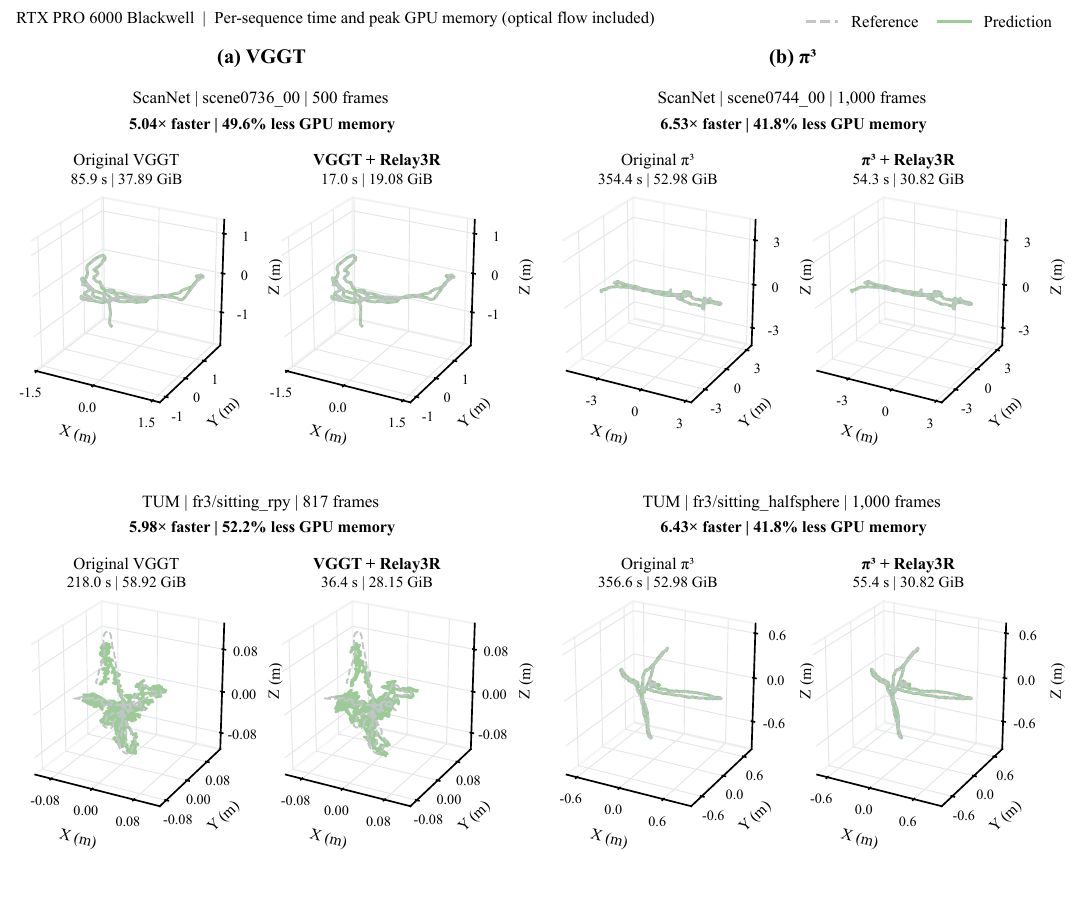}
    \captionof{figure}{\textbf{Camera-trajectory comparisons for VGGT and $\pi^3$.}
    (a) VGGT and (b) $\pi^3$ on long ScanNet and TUM sequences, comparing each original method (left) against the same method + Relay3R (right). Predictions are plotted in light green and reference paths in gray dashed curves. Each full trajectory is aligned once to its valid reference poses in scale, rotation, and translation; paired panels share the same view, axis bounds, and physical scale. Labels report per-sequence runtime (seconds) and peak GPU memory (GiB) on an RTX PRO 6000 Blackwell (including optical flow for Relay3R).}
    \label{fig:supp_paired_trajectories}
\end{minipage}
\par\vspace{\dbltextfloatsep}
}]

% Ensure the final \twocolumn[...] page in supp_qualitative ships cleanly.
\null

\end{document}